\pdfoutput=1
\newcommand{\extendedversion}{}
\documentclass[letterpaper]{article} 
\usepackage{aaai2027}  
\usepackage[hyphens]{url}  
\usepackage{graphicx} 
\usepackage{natbib}  
\usepackage{caption} 
\usepackage{booktabs}
\usepackage{amsmath,amssymb}
\usepackage{multirow}
\usepackage{xcolor} 
\newcommand{\method}{TWLR}
\newcommand{\methodfull}{Token-Wise Exclusive LoRA Routing}

\title{One Adapter per Token: Plug-and-Play Multi-Concept LoRA Composition\\
on Multimodal Diffusion Transformers}
\author{
    Yerin Yoon\textsuperscript{\rm 1,3},
    Ho Bae\textsuperscript{\rm 2,3}\corresponding
}
\affiliations{
    \textsuperscript{\rm 1}Division of Artificial Intelligence \& Software, Ewha Womans University, Seoul, Republic of Korea\\
    \textsuperscript{\rm 2}Department of Cyber Security, Ewha Womans University, Seoul, Republic of Korea\\
    \textsuperscript{\rm 3}CUBIG Corp.\\
    yerinyoon@ewhain.net, hobae@ewha.ac.kr  
}

\newcommand{\DMixHcFmoeVsLin}{+0.062}

\newcommand{\PMixHcFmoeVsLin}{0.0022}

\newcommand{\DMixHcAsymVsLin}{-0.025}

\newcommand{\DBiasScreen}{+0.022}

\newcommand{\PBiasScreen}{0.0086}

\newcommand{\DBiasConfirm}{+0.002}

\newcommand{\DCfMixFmoeVsLin}{+0.046}

\newcommand{\DBroadFmoeVsLin}{+0.042}

\newcommand{\DOrthoVsLin}{+0.009}

\newcommand{\POrthoVsLin}{0.44}
\newcommand{\NnOrthoVsLin}{200}

\newcommand{\DApowSpatial}{0.000}

\newcommand{\NnApowSpatial}{200}

\newcommand{\DApowBias}{+0.004}

\newcommand{\NnApowBias}{200}

\newcommand{\DApowKvall}{+0.002}

\newcommand{\NnApowKvall}{200}

\newcommand{\DApowHardblock}{-0.001}

\newcommand{\NnApowHardblock}{200}

\newcommand{\DApowHeadnoun}{+0.001}

\newcommand{\NnApowHeadnoun}{199}

\newcommand{\DAblRandomVsLin}{+0.047}

\newcommand{\DAblWholeOvFmoeVsRandom}{+0.039}

\newcommand{\DExtTplWhole}{+0.076}
\newcommand{\TExtTplWhole}{11.73}

\newcommand{\DExtTplRoutedVsLite}{+0.036}
\newcommand{\TExtTplRoutedVsLite}{7.54}

\newcommand{\DBindTxtoffVsFmoe}{-0.023}

\newcommand{\DWlBlockFourVsRandom}{-0.008}
\newcommand{\TWlBlockFourVsRandom}{-2.29}

\newcommand{\DWlBlockFourVsLin}{+0.039}

\newcommand{\DWlLiteTxtoffVsRandom}{-0.036}
\newcommand{\TWlLiteTxtoffVsRandom}{-6.44}

\newcommand{\DWlLiteTxtoffVsLin}{+0.011}
\newcommand{\TWlLiteTxtoffVsLin}{1.38}

\newcommand{\DWlRedrawVsRandom}{-0.002}
\newcommand{\TWlRedrawVsRandom}{-0.96}

\newcommand{\DXoverAVsFmoe}{+0.009}

\newcommand{\PXoverAVsFmoe}{0.0180}
\newcommand{\NnXoverAVsFmoe}{210}

\newcommand{\DXoverAVsLs}{+0.244}

\newcommand{\DXoverBVsLs}{-0.019}

\newcommand{\DMixexpFmoeVsLin}{+0.021}

\newcommand{\PMixexpFmoeVsLin}{0.0045}
\newcommand{\NnMixexpFmoeVsLin}{150}

\newcommand{\DMixexpLiteVsLin}{+0.026}

\newcommand{\DExtBFmoeVsLin}{+0.034}

\newcommand{\PExtBFmoeVsLin}{3{\times}10^{-12}}

\newcommand{\DExtBLsmVsLin}{+0.001}

\newcommand{\PExtBLsmVsLin}{0.81}

\newcommand{\DExtBLsmVsFmoe}{-0.033}

\newcommand{\PExtBLsmVsFmoe}{2{\times}10^{-7}}

\newcommand{\DExtBSsrVsFmoe}{-0.222}

\newcommand{\GateAurocOof}{0.736}
\newcommand{\GateOmFlagged}{24.6\%}
\newcommand{\GateOmUnflagged}{2.6\%}
\newcommand{\GateRiskRatio}{9.6}

\newcommand{\GateNn}{260}
\newcommand{\DivDemo}{0.21{\pm}0.11}

\newcommand{\DivStrong}{0.69{\pm}0.20}
\newcommand{\DivExt}{0.63{\pm}0.25}

\newcommand{\AlignSameClass}{0.31}
\newcommand{\AlignCrossClass}{0.20}
\newcommand{\AlignSameMin}{0.24}
\newcommand{\AlignCrossMax}{0.23}
\newcommand{\AlignNn}{8}
\newcommand{\AlignP}{8e-05}
\newcommand{\CovBaseKThree}{2.48}
\newcommand{\CovLinKThree}{2.21}
\newcommand{\CovFmoeKThree}{2.44}
\newcommand{\CovBaseKFour}{3.15}
\newcommand{\CovLinKFour}{2.79}
\newcommand{\CovFmoeKFour}{3.02}
\newcommand{\CovBaseKFive}{3.77}
\newcommand{\CovLinKFive}{3.56}
\newcommand{\CovFmoeKFive}{4.03}
\newcommand{\TiesFullFail}{100\%}
\newcommand{\TiesHalfFail}{73\%}
\newcommand{\KoneLiftSeg}{+0.198}
\newcommand{\KoneLiftNn}{259}
\newcommand{\MainMergeLiftSeg}{+0.015}
\newcommand{\KoneRetMain}{7.3\%}
\newcommand{\KoneCeilConfirm}{0.600}
\newcommand{\KoneCeilConfirmSeg}{0.494}

\newcommand{\RecovFromBase}{38\%}
\newcommand{\RecovFromMerge}{23\%}
\newcommand{\XsOwnFmoe}{.435}
\newcommand{\XsCrossFmoe}{.366}
\newcommand{\XsGapFmoe}{+.069}

\newcommand{\XsGapLin}{+.061}

\newcommand{\XsGapBase}{+.034}

\newcommand{\CostLite}{1.26$\times$}
\newcommand{\CostProbe}{1.55$\times$}

\newcommand{\CostLinAbs}{15.2}
\newcommand{\CostProbeAbs}{23.6}

\ifdefined\extendedversion
  \newcommand{\suppref}[1]{Part~\ref{#1}}
  \newcommand{\supptab}[1]{Table~\ref{#1}}
  \newcommand{\suppfig}[1]{Figure~\ref{#1}}
  \newcommand{\suppsec}[1]{Sec.~\ref{#1}}
\else
  \newcommand{\suppref}[1]{Part~\ref{#1} of the extended version}
  \newcommand{\supptab}[1]{Table~\ref{#1} of the extended version}
  \newcommand{\suppfig}[1]{Figure~\ref{#1} of the extended version}
  \newcommand{\suppsec}[1]{Sec.~\ref{#1} of the extended version}
\fi

\begin{document}
\maketitle

\begin{abstract}  
A LoRA adapter teaches a text-to-image model one new subject from a few photos, then loads and unloads without a trace.
Creators train and share such adapters across companies and open communities, so generating one learned subject is easy.
Generating two or more learned subjects in one image still fails: traits leak, positions go wrong, and identities drift.
On the strongest open backbones, blending the adapters at tuned ratios only rescales each subject's update. Every token still receives every adapter.
We reframe composition from blending adapters to binding, assigning each prompt word and each image patch to at most one owning concept.
Three findings ground the binding.
First, two adapters' updates collide rather than mix when summed on the same token, and the collision grows with training.
Second, no tested merge weight escapes: an update below its trained strength loses its subject.
Third, in the tested settings the base model, not the adapters, sets where each subject stands, as routing moves a subject less than a new seed does.
From these findings we propose \methodfull{} (\method{}), a generation-time binding with no retraining and no user-drawn layout.
We also enable plug-and-play over a loaded LoRA library through the same binding. The prompt alone picks which adapters act, and adapters it never names never touch the image.
On the MMDiT backbone FLUX, \method{} outperforms or matches every training-free composition method we test, on Qwen-Image it beats merging, and its Random Split configuration delivers most of the gain at $1.26\times$ merging's cost.
\end{abstract}

\begin{links}
    \link{Code}{https://github.com/yoonyerin/TWLR}  
\end{links}
\noindent\textit{This is the extended version of the paper accepted at AAAI 2027: the appendix (Parts A--G) follows the main text.}\par\medskip

\definecolor{figcat}{RGB}{235,130,20}
\definecolor{figclock}{RGB}{30,110,220}
\definecolor{figdog}{RGB}{40,140,60}
\definecolor{figduck}{RGB}{30,120,200}
\definecolor{figpurse}{RGB}{200,40,60}
\definecolor{figtwlr}{RGB}{26,111,184}
\definecolor{figmerge}{RGB}{194,59,34}
\begin{figure*}[!tbp]
  \centering
  \includegraphics[width=.95\textwidth]{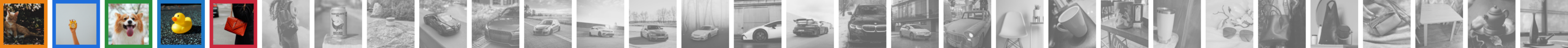}\\[2pt]
  {\small\textcolor{black!55}{30-adapter open pool\ \ (gray adapters stay loaded --- output bit-identical, verified)}}\\[1pt]
  {\small$\downarrow$}\\[3pt]
  \begin{minipage}[t]{.22\textwidth}
    \centering
    {\small\textbf{Disjoint subjects}}\\[2pt]
    \includegraphics[width=\linewidth]{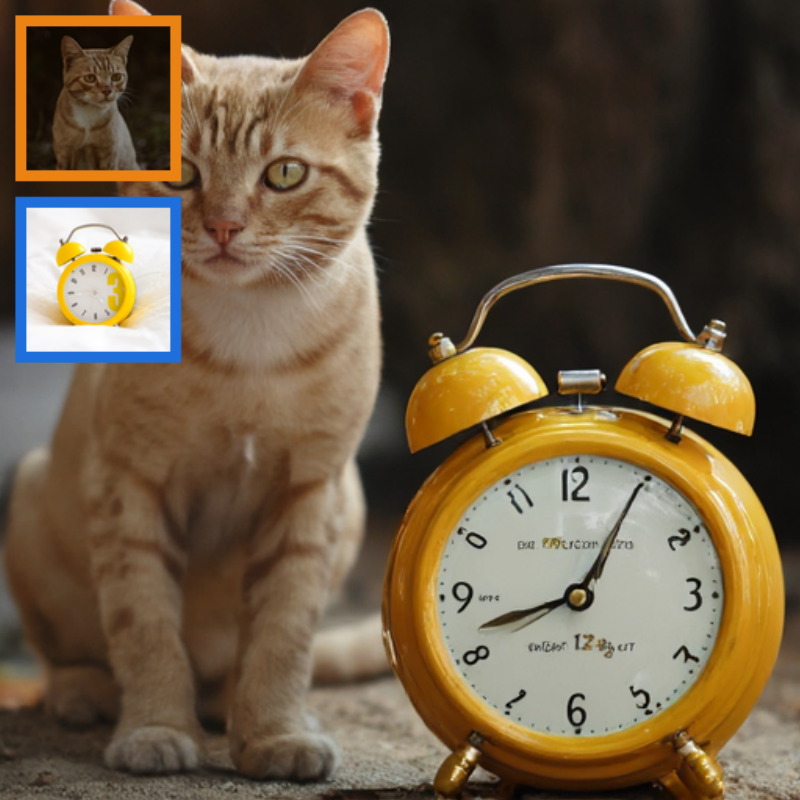}\\[2pt]
    {\small \textcolor{figcat}{cat} on the left and \textcolor{figclock}{clock} on the right}
  \end{minipage}\hspace{.01\textwidth}
  \begin{minipage}[t]{.22\textwidth}
    \centering
    {\small\textbf{Overlapping interaction}}\\[2pt]
    \includegraphics[width=\linewidth]{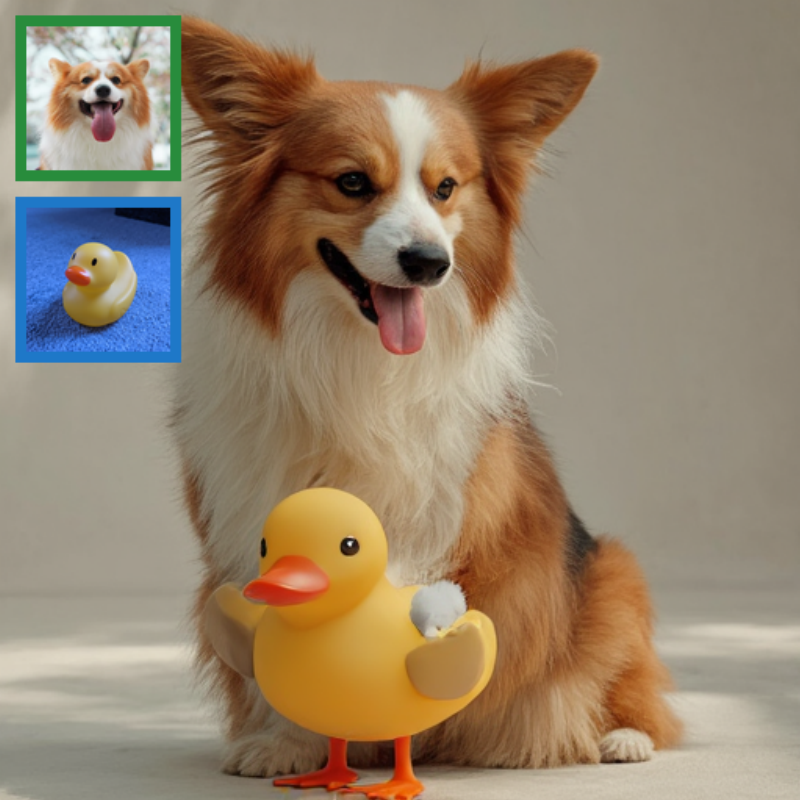}\\[2pt]
    {\small \textcolor{figdog}{dog} holding \textcolor{figduck}{duck toy}}
  \end{minipage}\hspace{.01\textwidth}
  \begin{minipage}[t]{.22\textwidth}
    \centering
    {\small\textbf{Attribute mixing}}\\[2pt]
    \includegraphics[width=\linewidth]{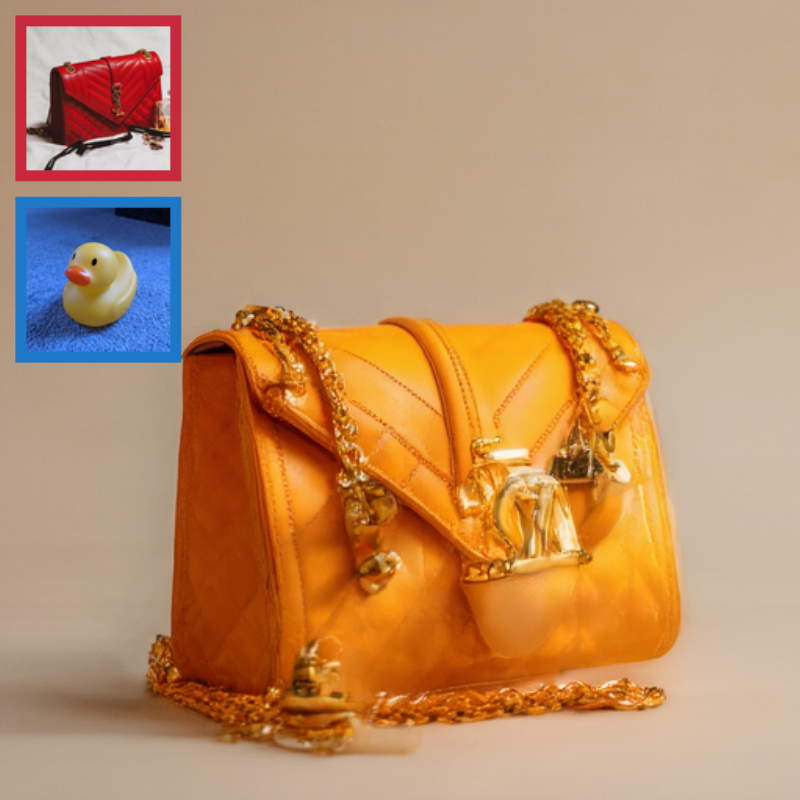}\\[2pt]
    {\small \textcolor{figpurse}{shape of the bag} + \textcolor{figduck}{color of the duck}}
  \end{minipage}
  \caption{\textbf{\method{} composes subjects from a loaded pool, one adapter per token.}
  Top: the 30-adapter pool, colored borders marking the adapters the prompt names; unnamed adapters leave the output bit-identical, so the library stays loaded. Bottom: \method{} outputs for the three scenarios, each subject's reference photo inset at the top left; same-seed merging and \method{} pairs are in \suppfig{fig:qual_full}.}
  \label{fig:teaser}
\end{figure*}


\section{Introduction}
\label{sec:intro}

A few photos teach a text-to-image model one new subject~\cite{ruiz2023dreambooth,gal2023image,kumari2023multi}, and Low-Rank Adaptation (LoRA)~\cite{hu2022lora} packs that lesson into a small adapter whose point is identity: the generated dog should be \emph{that} dog.
Creators train and share such adapters, from company libraries to open communities~\cite{po2024state}, and the natural next wish is to call several at once: your dog beside your sofa.

Composing separately trained adapters into one image has stayed hard~\cite{gu2024mixofshow,kumari2023multi}.
Three failures recur.
First, attribute leakage puts one subject's traits on another: the boots' texture creeps into the jacket~\cite{gu2024mixofshow,dalva2025lorashop}.
Second, spatial misplacement sends subjects to wrong regions: the lamp requested on the left appears on the right.
Third, identity loss pulls subjects away from their photos: a generic sofa where the catalogue sofa should be~\cite{po2024orthogonal}.

Existing repairs merge the updates at tuned ratios~\cite{ilharco2023task,yadav2023ties}, retrain or optimize a combination per pair or image~\cite{shah2025ziplora,liu2024mole,meral2025clora}, or ask the user for a per-image layout~\cite{ruan2024multibooth}.
None decides which adapter owns which token, a prompt word or an image patch.
On some backbones merging suffices.
On FLUX and Qwen-Image, the strongest open multimodal diffusion transformer (MMDiT) backbones~\cite{esser2024scaling}, it does not; those are the backbones we address.

The reason sits inside the LoRA update itself: once loaded, an update is global and soft, shifting every computation and firing on whatever resembles what it learned~\cite{hu2022lora,ilharco2023task,po2024orthogonal}.
One adapter per subject therefore still leaves both adapters answering the whole prompt.
To see what a repair needs, we trace adapter updates through generation and find three things.
First, two adapters' updates collide rather than mix when summed on the same token~\cite{shah2025ziplora,yadav2023ties}, and the harder the adapters were trained, the harder the collision.
Second, an adapter's update applied below its trained scale washes its subject out~\cite{gu2024mixofshow}, so turning adapters down trades the collision for identity.
Third, in the settings we test, placement rides the backbone, as routing moves a subject less than a new seed does, and the backbone's early attention~\cite{hertz2022prompt} already tells which named subjects will appear.
Together the findings locate LoRA composition failure in one missing decision, the token--concept--space binding: nothing ties an adapter to its own words and place, so a repair must stop two adapters from writing to the same token, keep each at trained strength, and leave the base model's placement alone.

That binding carries most of the repair.
Routing each word to its adapter and each image patch to one owner recovers \RecovFromMerge{} of the identity gap between merging and a single adapter, and \RecovFromBase{} of the gap from the base model.
A random patch division alone keeps most of that gain (Sec.~\ref{sec:ablations}), because, in the settings we test, the base model places each subject itself.
One case resists: subjects that share space, where a random draw cannot name the contested patches' owner.
Prompts differ in how much their subjects must share: nothing, a region, or the very same object.
Success differs with them: disjoint and overlapping prompts succeed when every subject keeps its identity in its place, and mixing prompts when the requested traits land on the one object (Sec.~\ref{sec:mixbound}).

Building on these findings, we propose \methodfull{} (\method{}), a generation-time token--concept--space binding that works with the grain of personalization: training already gives each subject a naming phrase of its own~\cite{ruiz2023dreambooth,gal2023image}.
A whole adapter library can therefore stay loaded while the prompt's own tokens pick the adapters to attach, and each bound adapter enters at its trained strength on the tokens it owns.
To divide contested space, an eight-step preview reads where the model places each subject~\cite{helbling2025conceptattention,kim2025seg4diff}.
Its masks apply wherever they describe a layout; a random division takes over where they collapse onto one object.

Our contributions are as follows.
\begin{itemize}
  \item We observe that weight merging, the community default, costs the adapters their identity, and confirm that identity survives composition best when each token carries a single adapter's update at its trained strength.
  \item We recast composition failure as one missing token--concept--space binding and repair it with token-based concept routing and an exclusive, gated division of the image patches, with no retraining and no user input.
  The repair matches or exceeds every training-free baseline on FLUX and beats merging on Qwen-Image, and adapters the prompt never names leave the image bit-identical.
  \item We propose a protocol that splits composition into three scenarios by the token relation each prompt demands, disjoint, overlapping and attribute mixing (Figure~\ref{fig:teaser}), each with its own analysis and route.
  \item We validate the account beyond FLUX.1-dev: the repair transfers to Qwen-Image, while SD3.5 and SD1.5 mark its boundary where merging already suffices, ComposLoRA and sixteen third-party adapters test the community's own releases, and CustomConcept101 a second subject suite.
\end{itemize}


\section{Related Work}
\label{sec:related}

\paragraph{Personalizing one subject.}
DreamBooth fine-tunes the model on a few photos so that a rare identifier phrase later renders the subject~\cite{ruiz2023dreambooth}.
Textual Inversion keeps the model frozen and learns the subject as a new token embedding instead~\cite{gal2023image}.
LoRA replaces the fine-tuning with a small low-rank weight update, cheap to train and share~\cite{hu2022lora}.
Whichever form the learning takes, each subject earns a naming phrase of its own; \method{} routes by that link.

\paragraph{Composing LoRAs.}
Prior methods bind adapters to tokens through user input, a training pass or post-hoc regional masks, and no route completes the binding.
Weight merging fixes merge weights in advance and then applies every loaded update to every token~\cite{ilharco2023task,yadav2023ties,yu2024dare}.
MultiBooth requires a layout box per subject~\cite{ruan2024multibooth}, and Mix-of-Show composes retrained adapters under user regional control~\cite{gu2024mixofshow}.
Training-time methods remove that user input by learning a gate or a constraint.
MoLE trains a gating network per mixture~\cite{liu2024mole}, ZipLoRA optimizes one merged adapter per pair~\cite{shah2025ziplora}, Orthogonal Adaptation pushes the constraint into each adapter's training~\cite{po2024orthogonal}, TARA installs a text-side tie by retraining every adapter~\cite{peng2026tara}, and ConceptSplit adapts each concept token-wise and disentangles attention during training~\cite{lim2025conceptsplit}.
Inference-time regional methods bind concept to space after the adapters have already acted.
LoRAShop blends per-adapter block outputs under attention-derived regions~\cite{dalva2025lorashop}, SSR-Merge routes all adapters through one fused subspace~\cite{nagara2026ssrmerge}, CLoRA and LaTexBlend optimize or merge per image~\cite{meral2025clora,wang2025latexblend}, and Cached Multi-LoRA schedules the adapters across denoising steps yet still sums their outputs on every token~\cite{zou2025cached}.
FreeFuse also routes at the update level on MMDiT~\cite{liu2026freefuse}.
It masks the image tokens per adapter but sums the adapters on every text token outside the trigger spans, so the text side keeps the collision; \suppref{app:partF} compares \method{} with FreeFuse head-on.
Across all three lines, each loaded adapter still acts on every token somewhere; none guarantees that a concept stays off the tokens that never named it, and Sec.~\ref{sec:illusion} measures the cost.
Unlike these approaches, \method{} routes plug-and-play over both text and image tokens at the update level, with nothing learned: each word and each patch has at most one owning adapter.


\section{Why Merging Fails: Three Findings}
\label{sec:illusion}
\label{sec:testbed}

This section traces the failure of summed adapters to three findings.
Interference between merged updates~\cite{yadav2023ties,shah2025ziplora} and early layout decisions~\cite{hertz2022prompt} are known.
Three things are new here: where the collision lives and how it grows with training (Sec.~\ref{sec:autopsy}), the trade by which turning adapters down only swaps collision for identity (Sec.~\ref{sec:catch22}), and the measurement that routing leaves the backbone's placement intact (Sec.~\ref{sec:placement}).

The analysis targets MMDiT and runs on thirty DreamBooth subjects trained on FLUX.1-dev (\suppref{app:partA}).
Composition requests fall into three scenarios by the token relation the prompt demands: \emph{disjoint} keeps subjects apart, \emph{overlapping} makes them touch, and \emph{attribute mixing} (henceforth \emph{mixing}) requests traits of two subjects on one object.
We score identity as similarity to each subject's reference photos (DINO) and preference by ImageReward (IR); Sec.~\ref{sec:experiments} defines every metric.
Throughout, \emph{base} is the backbone with no adapter active, and \emph{merging} is the linear $1/K$ merge of the $K$ called adapters; the \emph{confirmation cohort} is a held-out set of prompts and seeds, written and drawn only after the method was frozen; nothing in the design was tuned on them.

\label{sec:prelim}
An MMDiT backbone processes text and image as one token sequence, a \emph{token} being a prompt word piece or a latent patch~\cite{esser2024scaling}; the two sides meet only in a joint attention, whose image-to-text weights we write $A_{\text{VL}}$, one column per word and one row per patch, and a word's column lights up where its concept sits~\cite{helbling2025conceptattention,kim2025seg4diff}.
A LoRA adapter $k$ writes the \emph{update} $\Delta_k(x) = s_k B_k A_k x$ into each adapted linear layer $W_0$ at its trained scale $s_k$~\cite{hu2022lora}, on the text side and the image side alike (block structure, U-Net contrast: \suppref{app:partA}).

\subsection{Finding 1: Summed Adapter Updates Collide}
\label{sec:ladder}
\label{sec:lemma}
\label{sec:autopsy}
The first finding has an axis and a location: the harder the adapters were trained, the harder their updates collide, and the collision lives in the summed updates themselves.
To measure that axis, we merge adapter pairs and vary only how long the adapters train: 500, 1000 and 1500 steps give three levels (Table~\ref{tab:ladder}).

\begin{table}[!t]
  \caption{\textbf{The harder the adapters train, the less merging keeps.} Confirmation cohort; \method{} rows use the preview masks (Sec.~\ref{sec:imgmask}). Base anchors the preference ceiling, and 500-step merging falls below base even on identity; \method{} recovers both axes from the 1000-step level, and CLIP-T holds at base level.}
  \label{tab:ladder}
  \centering
  \small
  \begin{tabular}{@{}l@{\hspace{4pt}}c@{\hspace{4pt}}c@{\hspace{4pt}}c@{\hspace{4pt}}c@{\hspace{4pt}}c@{}}
    \toprule
    steps: arm & DINO & Seg DINO & Seg CLIP & CLIP-T & IR \\
    \midrule
    base, no LoRA & .288 & .318 & .713 & .248 & 1.00 \\
    500: merging & .241 & .270 & .694 & .239 & 0.40 \\
    500: \method{} & .284 & .326 & .707 & .244 & 0.81 \\
    1000: merging & .299 & .324 & .705 & .235 & 0.27 \\
    1000: \method{} & .355 & .387 & .717 & .245 & 0.82 \\
    1500: merging & .348 & .368 & .721 & .244 & 0.51 \\
    1500: \method{} & .405 & .452 & .738 & .247 & 0.76 \\
    \bottomrule
  \end{tabular}
\end{table}

Base anchors Table~\ref{tab:ladder}: it knows no subjects, and its clean images set the preference ceiling, which merging loses at every level; prompt following stays at base throughout.
Merging is already damaged at the 500-step level, $0.046$ DINO below base on paired images.
As the adapters train harder, merging keeps less and less of the single-adapter lift, to a small fraction at the strongest checkpoints (\KoneRetMain{}, Sec.~\ref{sec:catch22}; statistics: \suppref{app:partC}).
By update size, the most-downloaded public FLUX LoRAs sit between our 500- and 1000-step levels at the median, the top quarter at fully trained.
Merging's failure is a property of adapter training, not of any checkpoint.
A downloaded adapter shows no step count, so a repair must work at every training length.

We locate it by elimination.
Eight attention interventions~\cite{hertz2022prompt,chefer2023attendexcite}, from re-routing K/V pairs to hard-blocking all cross-subject attention, move no identity (\supptab{tab:autopsy}), and flat activation norms rule out scale.
What remains is what the adapters write into each token: the updates $\Delta_k$.
Much of what two adapters' updates write is the same change (cosine $0.248$--$0.295$), a push toward the shared class that lands twice under merging.
More training enlarges the updates, so more of that doubled push lands: the hardening of Table~\ref{tab:ladder} (\suppref{app:partC}).
The collision needs that shared component, so SD3.5, whose adapter pairs barely align, never breaks under merging (\supptab{tab:generality}).
Removing the sharing removes the failure, and, surprisingly, where the division falls plays little part: exclusive assignment recovers identity even under a random split of the image tokens, which we call the \emph{Random Split} (Sec.~\ref{sec:imgmask}; Table~\ref{tab:ablbody}, statistics in \supptab{tab:stats2}).
The assignment must also name the right subject and hold through the whole stack of blocks.
When we swap the two subjects' adapters, the recovery collapses to merging's level ($-0.050$).
When we redraw every token's owner at each layer, exclusive still but persistent no longer, identity drops by $0.012$.
Finding 1 thus hands the repair its core rule: one adapter per token, correctly named, held through the stack.

\begin{figure*}[!tbp]
  \centering
  \includegraphics[width=.87\textwidth]{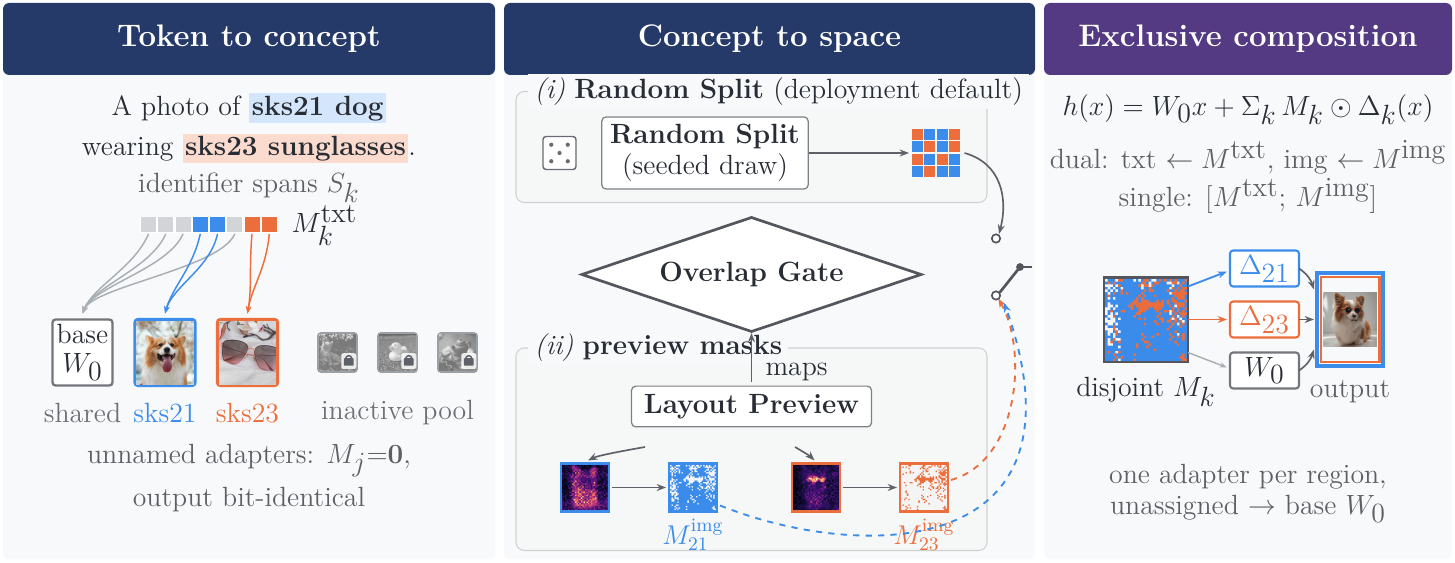}
  \caption{\textbf{One adapter per token.} Identifier spans tie prompt words to adapters; unnamed adapters stay locked, output bit-identical. The Layout Preview, an eight-step pass, always runs in the full configuration; the Overlap Gate reads its maps and keeps them wherever they describe a layout, switching to the Random Split when they collapse onto one object (the Random Split alone is the deployment default, Sec.~\ref{sec:protocol}); Eq.~\eqref{eq:fmoe} applies each owner's update at native scale.}
  \label{fig:method}
\end{figure*}

\subsection{Finding 2: No Tested Merge Weight Escapes}
\label{sec:catch22}
The second finding is a trade with no good side: no tested merge weight escapes.
We fix the adapters at their strongest checkpoints and sweep the \emph{merge weight} $w$, the fraction of each adapter's update entering the sum; the trained scale $s_k$ stays untouched inside each update.
Alone, each adapter lifts Seg DINO by $\KoneLiftSeg$ over base on its own prompts (the $K{=}1$ cohort of \suppref{app:partB}: 30 subjects, 10 seeds, paired per image).
Merged at $1/K$ on the main benchmark, the pair keeps $\MainMergeLiftSeg$ of it, \KoneRetMain{} (\supptab{tab:generality}).
Raising $w$ to $1.0$, full strength for every adapter, collapses generation: segmentation fails on 67\% of images and ImageReward drops to $-2.0$.
One adapter alone at $w{=}1.0$ stays stable; the collapse appears only when several updates land together.
Sweeping $w$ between the endpoints finds no good middle, and a smarter merge that trims and sign-resolves updates before summing (TIES-style~\cite{yadav2023ties}) collapses too (\supptab{tab:wsweep}).
Independent weights do no better: held-out Seg DINO is $.368$ at $(0.5, 0.5)$, $.381$ at $(0.8, 0.2)$ and $.164$ at $(0.5, 1.0)$, against $.452$ for \method{} with the preview's masks (\supptab{tab:wsweep}).
Two lessons follow: keep each adapter at its trained strength, since a diluted update surrenders the identity that training bought, and remove the collision of Finding 1 rather than rescale it.

\subsection{Finding 3: Placement Rides the Backbone}
\label{sec:placement}
The third finding is a measurement, scoped to the settings we test: the backbone, not the adapters, governs placement.
Training-free methods already read layouts from the base model's early attention and assume the adapters leave the layout alone~\cite{dalva2025lorashop}; we measure the assumption.
On held-out left/right prompts \method{} satisfies the relation on 71\% of images, merging on 69\%, base on 77\%, and the regional baseline, which masks block outputs, on 21\% (\supptab{tab:layout}; the base rate: \suppref{app:partB}).
Routing also moves a subject less than a new seed does, a median centroid shift of 5.8\% of the image width against 6.6\% on the main benchmark and 5.3\% against 6.9\% held-out (\suppref{app:partB}).
In the settings we test, the layout we read sits in the joint attention's image-to-text pattern $A_{\text{VL}}$, most sharply at mid depth, and we never mask it.
The signal also comes early~\cite{hertz2022prompt}: eight denoising steps in, the joint attention already predicts which subjects will appear (AUROC $\GateAurocOof$, a presence prediction; \suppref{app:partA}), and its maps are what the Layout Preview reads (Sec.~\ref{sec:imgmask}).
Transport does the rest.
Attention mixes token values at every step, so each update's content reaches every patch whichever owner holds it (\suppref{app:partC}), and this mixing is not the collision: it averages content that clean, full-strength updates already wrote.
That is why the Random Split works from any draw: \emph{the injection site need not be the output site}.
Exclusivity keeps the strength, the backbone keeps the scene, and Sec.~\ref{sec:method} makes it the rule.

\subsection{No Patch Needs Two Owners}
\label{sec:mixbound}
One case sits outside these findings, because sharing is the request itself: attribute mixing wants both adapters on the same patches, color from one and shape from the other.
The blending is right; the place is wrong.
Blending inside the weight matrices is what Sec.~\ref{sec:autopsy} ruled out, so exclusivity keeps every weight matrix clean and leaves blending to attention, the layer that already binds ``red'' to a car.
Exclusive routing therefore needs no change for mixing: the requested traits land on the object, while fusing the two identities stays open, a boundary we measure rather than claim (\suppref{app:partD}).
Sharing space is different: where subjects touch, a random draw can hand a patch to the wrong subject, so ownership there must follow the layout the model itself predicts (Sec.~\ref{sec:imgmask}).


\section{Method: \methodfull}
\label{sec:method}

Each finding leaves the repair one requirement: no two adapters may write to the same token, and each token's owner must hold through the whole stack (Sec.~\ref{sec:autopsy}); every applied update must keep its trained strength (Sec.~\ref{sec:catch22}); and the base model's placement must stay untouched (Sec.~\ref{sec:placement}).
On a prompt word the owner names which concept the word calls, token to concept; on an image patch it gives that concept its place, concept to space.
\methodfull{} (\method{}) meets all three with one design (Figure~\ref{fig:method}): the prompt calls the adapters and binds the words (Sec.~\ref{sec:txtmask}), the image patches are divided among the called adapters (Sec.~\ref{sec:imgmask}), and every adapted layer applies one owner per token at native scale, the rule we state first (Sec.~\ref{sec:rule}).
None of the three stages trains, needs a layout or modifies an adapter.

\subsection{The Exclusive Composition Rule}
\label{sec:rule}
Every adapted layer carries the frozen $W_0$ and each adapter's update $\Delta_k(x)$ at native scale $s_k$ (Sec.~\ref{sec:prelim}).
For a layer input $x$, merging computes the layer output $h(x) = W_0 x + \frac{1}{K}\sum_k \Delta_k(x)$, so every token receives a diluted mixture of all $K$ updates.
We replace the mixture with a routed sum:
\begin{equation}
  h(x) \;=\; W_0 x \;+\; \sum_{k} M_k \odot \Delta_k(x).
  \label{eq:fmoe}
\end{equation}
Here $\odot$ applies each update only where its mask allows, and $M_k$ is adapter $k$'s ownership list, a 1 on each token it owns; the lists never overlap.
The sum then simplifies at each token: an owned token keeps only its owner's update, exactly what a single-adapter model computes there, and an unowned token keeps base.
We call this property the \emph{single-adapter equivalence}, and it survives only where exclusivity is total: one unrouted layer would sum both updates on its tokens, exactly the collision Sec.~\ref{sec:autopsy} located.
The rule therefore covers every adapted layer, all 342 on FLUX.1-dev, with each token's owner persisting from the first to the last.
The equality holds for the current layer's LoRA update at a fixed input activation; it does not make the trajectory or the attention single-adapter, since earlier layers and attention mix information across owners.
The rule is layer-wise by design: each token's computation is owned, sharing between tokens is not, so ownership addresses identity loss and attribute leakage, the two faces of the collision, while placement stays with the backbone, whose attention we never mask (Sec.~\ref{sec:placement}).

\begin{table*}[!tbp]
  \caption{\textbf{\method{} leads every composition method on both identity metrics and recovers \RecovFromBase{} of the identity gap from base on prompts and seeds never used in development.}
  Left: the 28-prompt benchmark, seed-paired; its DINO column pools in the 30-prompt broad cohort ($n{=}580$ per arm, other columns $n{=}280$). Right: the held-out confirmation cohort, unseen prompts and seeds, DINO by scenario (counts: \suppref{app:partA}). The single-adapter row is the $K{=}1$ upper bound, each subject rendered alone (\suppref{app:partB}); bounds are excluded from the ranking, CLIP-T and IR are not comparable for it (single-subject prompt), and its scenario columns score each prompt's subjects rendered alone. Left/right accuracy: Sec.~\ref{sec:placement}; owner-swap control: Sec.~\ref{sec:autopsy} and \suppref{app:partB}. Best value per column bold, second best underlined; italicized \method{} rows are the two single-source configurations (Random Split only is the deployment default, Sec.~\ref{sec:protocol}), and the base row is an anchor. LoRAShop collapses on fully trained adapters (\supptab{tab:oor}) and is compared on third-party adapters in Table~\ref{tab:ext20}.}
  \label{tab:main}\label{tab:confirm}
  \centering
  \small
  \begin{tabular*}{\textwidth}{@{\extracolsep{\fill}}lccccccccc@{}}
    \toprule
    & \multicolumn{4}{c}{Main benchmark} & \multicolumn{5}{c}{Unseen prompts \& seeds} \\
    \cmidrule(lr){2-5} \cmidrule(lr){6-10}
    & \multicolumn{2}{c}{Identity} & & & \multicolumn{4}{c}{DINO$\uparrow$ by scenario} & Seg \\
    \cmidrule(lr){2-3} \cmidrule(lr){6-9}
    Method & DINO$\uparrow$ & Seg DINO$\uparrow$ & CLIP-T$\uparrow$ & IR$\uparrow$ & disj. & overlap. & mixing & all & DINO$\uparrow$ \\
    \midrule
    Single adapter ($K{=}1$ upper bound) & .640 & .476 & --- & --- & .579 & .629 & .613 & .600 & .494 \\
    Base, no LoRA & .351 & .333 & .245 & .610 & .309 & .219 & .314 & .288 & .318 \\
    \midrule
    \multicolumn{10}{@{}l}{\emph{Weight-space merging}} \\
    Linear $1/K$ merge & .396 & .347 & .240 & .225 & .357 & .299 & .378 & .348 & .368 \\
    \multicolumn{10}{@{}l}{\emph{Decoding-level composition}} \\
    LoRA Switch & .403 & .363 & .241 & .370 & .351 & .287 & .416 & .352 & .386 \\
    LoRA Composite & .404 & .352 & \underline{.242} & .419 & .362 & .298 & .387 & .352 & .384 \\
    \multicolumn{10}{@{}l}{\emph{Update-level routing}} \\
    \emph{\method{}: Random Split only} & .430 & \underline{.405} & \textbf{.243} & \textbf{.552} & \underline{.404} & .348 & \textbf{.422} & \underline{.395} & .434 \\
    \emph{\method{}: preview masks always} & \textbf{.436} & \textbf{.415} & \textbf{.243} & .536 & \textbf{.410} & \textbf{.387} & .413 & \textbf{.405} & \underline{.452} \\
    \textbf{\method{}: full} & \underline{.435} & \textbf{.415} & \textbf{.243} & \underline{.549} & \textbf{.410} & \underline{.381} & \underline{.420} & \textbf{.405} & \textbf{.455} \\
    \bottomrule
  \end{tabular*}
\end{table*}

\subsection{Token to Concept}
\label{sec:txtmask}
The first stage turns the prompt into the call list and the text masks: training already burns each concept into a trigger phrase that prompts then invoke~\cite{ruiz2023dreambooth,gal2023image}.
\method{} keeps a ledger of each loaded adapter's trigger phrase and aliases, and matches them in the prompt.
The matched tokens form adapter $k$'s \emph{identifier span} $S_k$, and the text half of its ownership list, written $M^{\text{txt}}_k$, marks those tokens.
No text token ever has two owners, and repeated phrases bind per occurrence in prompt order (\suppref{app:partE}).
The prompt thus routes the whole pool: an adapter it never names gets no span and no mask, its term in Eq.~\eqref{eq:fmoe} is zero, and the output stays bit-identical at any pool size (\suppref{app:partB}).

\subsection{Concept to Space}
\label{sec:imgmask}
The second stage divides the image tokens among the called adapters.
Any disjoint division removes the overlap: each patch carries one adapter at full trained strength (Eq.~\eqref{eq:fmoe}) and, in the settings we test, the backbone itself delivers that content to the subject's place (Sec.~\ref{sec:placement}; \suppref{app:partC}).
The Random Split of Sec.~\ref{sec:autopsy} meets the image side's demands (somewhere to inject for every called adapter, no patch with two owners, an owner that holds through the stack) with a fair draw: each patch goes to one of the $K$ called adapters, drawn once and kept for the whole generation.
This default closes the binding with no guess about layout and carries the bulk of the repair (Sec.~\ref{sec:ablations}).

The Random Split is weakest where subjects touch: every patch still has one rightful owner but the owners interleave, so a contested patch receives both identities and nothing in a random draw says which belongs.
Location must be assigned there, and the layout legible in $A_{\text{VL}}$, early and at mid depth, supplies it (Sec.~\ref{sec:placement}).
Two modules read that layout: a \emph{Layout Preview} that turns it into masks, and an \emph{Overlap Gate} that decides whether the masks can be trusted.
The Layout Preview runs eight steps at the target seed with routing off and the $K$ named adapters merged at equal weight, and records the image-to-text attention $A_{\text{VL}}$ at one mid-depth block (block 14 of 19 dual blocks), averaged over heads and steps.
Each named subject gets one soft map from its identifier columns,
\begin{equation}
\begin{aligned}
  a_k(p) &= \tfrac{1}{|S_k|}\textstyle\sum_{t \in S_k} A_{\text{VL}}[p, t],\\
  m_k(p) &= \sigma\big(\kappa\,(a_k(p)/\max_{p'} a_k(p') - \tau_s)\big),
\end{aligned}
  \label{eq:maps}
\end{equation}
with $\kappa{=}10$ and $\tau_s{=}0.3$ fixed once.
The maps become exclusive image-side lists $M^{\text{img}}_k$: patch $p$ goes to $\arg\max_k m_k(p)$ when that value exceeds $\tau{=}0.3$ (both thresholds are $0.3$), and to no adapter, the base computation, otherwise.
The Overlap Gate reads the same maps and decides whether they describe a layout at all.
With $p_k = m_k/\sum_{p} m_k(p)$ and $R_k$ the smallest set of patches holding $90\%$ of $p_k$'s mass,
\begin{equation}
\begin{aligned}
  c &= \max_{i<j}\,|R_i \cap R_j|\,/\,\min(|R_i|,|R_j|),\\
  M^{\text{img}} &= \text{Random Split if } c > \theta, \text{ else the preview masks},
\end{aligned}
  \label{eq:gate}
\end{equation}
with $\theta{=}0.9275$ frozen on one seed of the main benchmark before the held-out cohort was scored.
The maps govern ownership wherever they describe a layout.
When they collapse onto one object, the mixing case of Sec.~\ref{sec:mixbound}, the Random Split takes over.
In practice the gate keeps the preview's masks on 72\% of overlapping images, takes each source on about half of disjoint images, where either division works (Table~\ref{tab:ablbody}), and falls back on 84\% of mixing images (\suppref{app:partA}; validation in Table~\ref{tab:main}).
The second pass then regenerates at the same seed under Eq.~\eqref{eq:fmoe}; Sec.~\ref{sec:ablations} measures what each stage contributes.


\section{Experiments}
\label{sec:experiments}

The experiments answer three questions: does routing recover what merging loses and survive held-out confirmation (Sec.~\ref{sec:main}); does it plug and play with community adapters as released and travel across backbones (Sec.~\ref{sec:community}); and which module carries the repair (Sec.~\ref{sec:ablations}).

\subsection{Setup}
Evaluation instantiates the scenario protocol of Sec.~\ref{sec:illusion}, each prompt labeled at writing time~\cite{huang2023t2icompbench}.
The \emph{main benchmark} spans the three scenarios over the 30 trained subjects, the \emph{confirmation cohort} re-tests every claim on fresh prompts and seeds drawn after the method froze, and a broad cohort reaches the adapters the suite leaves unseen (counts, seeds, settings: \suppref{app:partA}).
Identity is what an adapter is for, so it anchors the evaluation.
The primary metric, \emph{DINO}, is whole-image DINOv2 similarity to the references~\cite{oquab2024dinov2}, best match per subject averaged over prompted subjects, and CLIPSeg regions, scored the same way, give \emph{Seg DINO} and \emph{Seg CLIP}~\cite{luddecke2022clipseg}.
CLIP-T scores prompt fidelity, ImageReward preference~\cite{xu2024imagereward}, and the \emph{segmentation-failure rate} counts images where CLIPSeg locates no region for a prompted subject.
\label{sec:protocol}In \emph{\method{}: full}, the Overlap Gate chooses the Random Split or the preview masks per image (Sec.~\ref{sec:imgmask}); variant rows fix one strategy.
Random Split only is the deployment default (no preview, $1.26\times$ merging's cost); full is the headline configuration, and both appear in Table~\ref{tab:main}.
Baselines run on the same adapters, prompts and seeds under their official code~\cite{dalva2025lorashop,nagara2026ssrmerge,zhong2024multi}; methods that retrain or optimize per image run on SD1.5 (\suppref{app:partF}).
We report means and paired differences; per-image statistics and the null control are in \suppref{app:partB}.

\subsection{Main Results}
\label{sec:mainresult}
\label{sec:main}
Table~\ref{tab:main} shows identity gains for \method{} over merging and both decoding-level baselines, LoRA Switch and Composite~\cite{zhong2024multi} (qualitative: \suppref{app:partG}).
Merging collapses ImageReward; \method{} restores it to near base, and CLIP-T stays at base level.

\label{sec:confirm}
\textbf{Held-out confirmation.} \method{} beats merging in every scenario and LoRA Switch overall (Table~\ref{tab:confirm}).
Against the single-adapter upper bound, \method{} recovers \RecovFromBase{} of the gap from base, \RecovFromMerge{} from merging.
The gain survives every control: routing each subject's words to the other subject's adapter collapses it.
Outputs copy no training photo and match their own subject, not a same-class stranger.
Segmentation dropouts change no ordering, and seed diversity does not shrink.
Automated judges from two model providers score per-concept preservation under DreamBench++~\cite{peng2024dreambench}; both rank \method{} first (\suppref{app:partB}).
On mixing prompts routing improves trait placement, $+0.051$ over merging on an external BLIP-VQA rubric (\suppref{app:partD}).

\begin{table}[!t]
  \caption{\textbf{Exclusive assignment at native scale is the best cell, and both halves of the binding carry load.} Paired DINO deltas on the confirmation cohort (statistics: \supptab{tab:stats2}).}
  \label{tab:ablbody}
  \centering
  \small
  \begin{tabular*}{\columnwidth}{@{\extracolsep{\fill}}lr@{}}
    \toprule
    Variant & $\Delta$DINO \\
    \midrule
    \multicolumn{2}{@{}l}{\emph{Factorial, vs.\ linear merging}} \\
    \quad exclusive, native scale & $+.0573$ \\
    \quad exclusive, $1/K$ scale & $+.0111$ \\
    \quad soft, native scale & $-.0490$ \\
    \quad soft, $1/K$ scale & $+.0156$ \\
    \quad normalized soft & $+.0385$ \\
    \midrule
    \multicolumn{2}{@{}l}{\emph{Cutting the binding, vs.\ full method}} \\
    \quad token-to-concept off & $-.0233$ \\
    \quad concept-to-space off & $-.0822$ \\
    \quad text/image sides swapped & $-.0473$ \\
    \midrule
    \multicolumn{2}{@{}l}{\emph{Layout worth, vs.\ the Random Split}} \\
    \quad disjoint & $+.0053$ \\
    \quad overlapping & $+.0390$ \\
    \quad attribute mixing & $-.0085$ \\
    \bottomrule
  \end{tabular*}
\end{table}

\paragraph{Relation to LoRAShop and FreeFuse.}
LoRAShop also assigns regions exclusively but blends block outputs by region after all $K$ adapters have run on every token, so its masks act after the collision~\cite{dalva2025lorashop}.
On adapters retrained under the community-default recipe, whose updates are the largest we measure, it collapses harder while \method{}'s margin grows (\suppref{app:partE}).
Routing adds little to merging's cost: 15.2\,s per $512^2$ image for merging, 19.1\,s for the Random Split only and 23.6\,s with the preview, against 208.8\,s for LoRAShop (\supptab{tab:efficiency}).
FreeFuse routes image tokens but sums the adapters on text~\cite{liu2026freefuse}.
Under its released code on the main benchmark at $1024^2$ it scores $.374$ Seg DINO against \method{}'s $.428$, and its text rule alone lowers \method{} to $.367$ (\suppref{app:partF}).

\begin{table}[!tbp]
  \caption{\textbf{External validation, one claim per panel.} \emph{Top}: on ComposLoRA under its official GPT-4o rubric, both orders, \method{} sits at or above every baseline; $\Delta$ = \method{} $-$ baseline. \emph{Bottom}: on held-out third-party pairs, DINO puts \method{} ahead of merging and LoRAShop (matched: our $512^2$ settings); admission rule in \suppsec{app:ext20} (External 16-Adapter Cohort). Best value per column bold, second underlined.}
  \label{tab:composlora}\label{tab:ext20}
  \centering
  \small
  \begin{tabular}{@{}lccc@{}}
    \toprule
    \multicolumn{4}{@{}l}{\emph{ComposLoRA (official rubric)}} \\
    \method{} vs. & $\Delta$Comp. & $\Delta$Image & win/loss/tie \\
    \midrule
    Linear $1/K$ merge & $+0.048$ & $+0.205$ & 34/28/11 \\
    LoRA Switch & $+0.123$ & $+0.033$ & 26/18/17 \\
    LoRA Composite & $+0.066$ & $+0.046$ & 30/20/26 \\
    \midrule
    \multicolumn{4}{@{}l}{\emph{Sixteen third-party adapters (18 held-out pairs)}} \\
    Method & DINO$\uparrow$ & \multicolumn{2}{c}{$\Delta$ vs.\ merging} \\
    \midrule
    Linear $1/K$ merge & .368 & \multicolumn{2}{c}{---} \\
    LoRAShop (matched) & \underline{.370} & \multicolumn{2}{c}{$+.001$} \\
    SSR-Merge & .180 & \multicolumn{2}{c}{$-.188$} \\
    \textbf{\method{} (ours)} & \textbf{.402} & \multicolumn{2}{c}{$+.034$} \\
    \bottomrule
  \end{tabular}
\end{table}

\subsection{Beyond Our Testbed}
\label{sec:community}
The target regime is a loaded shelf: all thirty adapters stay resident and unnamed ones leave the output bit-identical (\suppref{app:partB}).
Sixteen adapters released by other creators, training recipes unseen, compose held-out pairs, the regime Sec.~\ref{sec:ladder} demanded.
\method{} sits above merging while LoRAShop stays at merging's level, its block-output masks adding placement the backbone already provides in these settings (Sec.~\ref{sec:placement}).
\method{} also transfers without regression beyond our benchmark: on ComposLoRA no comparison favors a baseline and image quality improves (Table~\ref{tab:ext20}).
A table in \suppref{app:partF} gathers all eight settings, including the broad cohort of 21 unseen adapters ($\DBroadFmoeVsLin$ Seg DINO over merging) and a CustomConcept101 cohort of 101 pairs that repeats the ordering ($.259$ DINO against merging's $.213$).
\label{sec:generality}The repair also travels across backbones: on Qwen-Image~\cite{wu2025qwenimage} merging keeps 66\% of the single-adapter lift and \method{} adds $+0.071$ DINO.
On SD3.5~\cite{esser2024scaling}, whose updates barely align, merging never breaks, as the collision account predicts, and exclusive masking costs $-0.034$ and $-0.040$ whole-image DINO, as on SD1.5 (\supptab{tab:generality}).

\subsection{What Each Module Contributes}
\label{sec:ablations}
\textbf{The rule.} When assignment (exclusive or soft) is crossed with scale (native or $1/K$), exclusive assignment at native scale is the best cell (Table~\ref{tab:ablbody}).
Normalized soft routing also clears merging, so exclusivity is the best-performing choice rather than a necessity; a sweep of the update budget confirms native scale, and orthogonalizing the updates instead of routing them stays at merging (\suppref{app:partC}).
\textbf{Identifier spans} bind each word to its adapter; removing them degrades identity yet stays above merging, and removing \textbf{the image-side division} (concept-to-space off) drops identity below merging (Table~\ref{tab:ablbody}).
The draw is immaterial: three draws score within $.007$ Seg DINO of one another, and identity is flat for any first-adapter share above $.1$ (\suppref{app:partC}).
\textbf{The Layout Preview} assigns real places and justifies its extra pass where subjects share space, $\DAblWholeOvFmoeVsRandom$ on overlapping prompts.
\textbf{The Overlap Gate} matches the mask source to the scenario: pooled quality equals the forced preview masks, the mixing fallback imposes no layout where none exists, and its per-image choice survives the family-wise correction (\suppref{app:partB}).


\section{Conclusion}
LoRA composition failure reduces to a missing token--concept--space binding; one adapter per token at trained scale supplies it and recovers \RecovFromBase{} of the identity gap from base.
The repair's limits are measured.
On mixing prompts \method{} places the requested traits better than merging ($.894$ against $.843$ BLIP-VQA) but fuses two identities no better.
The margin over merging persists to $K{=}8$ ($+.077$, $+.038$, $+.020$ Seg DINO at $K{=}4$, $6$, $8$), but from $K{=}4$ on no method we test exceeds base; we tested to $K{=}8$ and claim no further.
Routing binds on the trigger or a registered alias (class synonym $+.074$, omitted trigger $+.066$ over merging); a free paraphrase with no alias stays unrouted by design, keeping the pool invariant.
In practice the Random Split only configuration is the default at $1.26\times$ merging's cost; the preview pays its $1.55\times$ on overlapping prompts (Table~\ref{tab:ablbody}).

\section*{Acknowledgments}
This work was supported by Institute of Information \& communications Technology Planning \& Evaluation (IITP) grant funded by the Korea government (MSIT) (No.~RS-2025-02215344, Development of AI Technology with Robust and Flexible Resilience Against Risk Factors).
This research was supported by Basic Science Research Program through the National Research Foundation of Korea (NRF) funded by the Ministry of Education (RS-2025-00558466).
This work was supported by Institute of Information \& communications Technology Planning \& Evaluation (IITP) under the Leading Generative AI Human Resources Development (IITP-2027-RS-2026-25546026) grant funded by the Korea government (MSIT).
This work was supported by the Scaleup TIPS Program [RS-2024-00508796] funded by the Ministry of SMEs and Startups (MSS, Korea) in 2026.

\clearpage
\renewcommand{\thesection}{\Alph{section}}\setcounter{section}{0}

\appendix
\begin{center}{\large\textbf{Appendix Contents}}\end{center}
\noindent\textbf{\ref{app:partA}~~Implementation and Protocol Details}\dotfill\pageref{app:partA}\\
\hspace*{1em}\ref{app:prelim}~MMDiT Blocks and LoRA Updates\dotfill\pageref{app:prelim}\\
\hspace*{1em}\ref{app:impl}~Implementation Details\dotfill\pageref{app:impl}\\
\hspace*{1em}\ref{app:gate}~Layout Preview Details\dotfill\pageref{app:gate}\\
\hspace*{1em}\ref{app:extprompts}~Externally Authored Prompt Templates\dotfill\pageref{app:extprompts}\\
\hspace*{1em}\ref{app:prereg}~Predictions Fixed Before Measuring\dotfill\pageref{app:prereg}\\[2pt]
\noindent\textbf{\ref{app:partB}~~Statistics, Controls, and Judges}\dotfill\pageref{app:partB}\\
\hspace*{1em}\ref{app:stats}~Statistical Details\dotfill\pageref{app:stats}\\
\hspace*{1em}\ref{app:controls}~Controls on the Identity Claim\dotfill\pageref{app:controls}\\
\hspace*{1em}\ref{app:judge}~MLLM Judge Protocol\dotfill\pageref{app:judge}\\
\hspace*{1em}\ref{app:prop1}~Bit-Identical Verification of Pool Invariance\dotfill\pageref{app:prop1}\\
\hspace*{1em}\ref{app:nullctl}~What the Null Control Caught\dotfill\pageref{app:nullctl}\\[2pt]
\noindent\textbf{\ref{app:partC}~~Mechanism Analyses}\dotfill\pageref{app:partC}\\
\hspace*{1em}\ref{app:autopsy}~Autopsy Arm Details\dotfill\pageref{app:autopsy}\\
\hspace*{1em}\ref{app:align}~Delta Alignment and Delta Magnitude\dotfill\pageref{app:align}\\
\hspace*{1em}\ref{app:pairtype}~Alignment by Pair Type\dotfill\pageref{app:pairtype}\\
\hspace*{1em}\ref{app:ladder}~The Training-Length Axis\dotfill\pageref{app:ladder}\\
\hspace*{1em}\ref{app:res}~Native-Resolution Check\dotfill\pageref{app:res}\\
\hspace*{1em}\ref{app:whylite}~Which Mask Half Buys Which Failure\dotfill\pageref{app:whylite}\\[2pt]
\noindent\textbf{\ref{app:partD}~~Scenario Boundaries}\dotfill\pageref{app:partD}\\
\hspace*{1em}\ref{app:mixing}~Attribute Mixing\dotfill\pageref{app:mixing}\\
\hspace*{1em}\ref{app:style}~Subject $\times$ Style Composition\dotfill\pageref{app:style}\\[2pt]
\noindent\textbf{\ref{app:partE}~~Baseline Fairness and Reproduction}\dotfill\pageref{app:partE}\\
\hspace*{1em}\ref{app:fairness}~Baseline Fairness and Reproduction Notes\dotfill\pageref{app:fairness}\\
\hspace*{1em}\ref{app:prevalence}~Where Our Adapters Sit Among Public Releases\dotfill\pageref{app:prevalence}\\[2pt]
\noindent\textbf{\ref{app:partF}~~External Validation and Generality}\dotfill\pageref{app:partF}\\
\hspace*{1em}\ref{app:composlora}~External Benchmark (ComposLoRA)\dotfill\pageref{app:composlora}\\
\hspace*{1em}\ref{app:tg}~Training-Time Methods on the SD1.5 Benchmark\dotfill\pageref{app:tg}\\
\hspace*{1em}\ref{app:extcohort}~The Four-Adapter External Cohort\dotfill\pageref{app:extcohort}\\
\hspace*{1em}\ref{app:cc101}~CustomConcept101\dotfill\pageref{app:cc101}\\
\hspace*{1em}\ref{app:kceiling}~Concept Coverage at High $K$\dotfill\pageref{app:kceiling}\\[2pt]
\noindent\textbf{\ref{app:partG}~~Supplementary Figures}\dotfill\pageref{app:partG}
\vspace{6pt}
\hrule
\vspace{8pt}

\section{Implementation and Protocol Details}
\label{app:partA}
This part records what every experiment shares: the routing implementation, the Layout Preview protocol, the prompt suites, and the pre-registered design notes; later parts state only their deltas.

\subsection{MMDiT Blocks and LoRA Updates}
\label{app:prelim}
This subsection expands the preliminaries of Sec.~\ref{sec:prelim}.
An MMDiT backbone processes text and image as one token sequence, through a stack of two kinds of blocks~\cite{esser2024scaling}.
A \emph{token} is an element of that sequence: a \emph{text token} is a prompt word piece, an \emph{image token} is a latent patch.
A \emph{dual block} first processes the two sides separately: text tokens pass through their own projections and feed-forward path, image tokens through theirs.
The two sides meet only in the middle, a joint attention over the concatenated sequence.
Attention is the only operation that moves information between tokens: every block rebuilds each token as a weighted mix of all the others, so what finally appears at a patch is assembled from the whole sequence~\cite{esser2024scaling}.
In a \emph{single block}, the separation ends: text and image tokens share one set of projections.
U-Net backbones keep a separate cross-attention module where text places content and control methods read layouts~\cite{hertz2022prompt,chefer2023attendexcite}; MMDiT has no such module, and both jobs fall to the same joint attention.
There, every image token also looks at every prompt word, and we write these image-to-text attention weights $A_{\text{VL}}$: one column per word, one row per image patch.
A word's column lights up exactly where its concept sits in the image~\cite{helbling2025conceptattention,kim2025seg4diff}, and the early denoising steps already fix the layout~\cite{hertz2022prompt}; we build on both facts in Secs.~\ref{sec:placement} and \ref{sec:imgmask}.
A LoRA adapter changes exactly these blocks: adapter $k$ writes a small change, the \emph{update} $\Delta_k(x) = s_k B_k A_k x$, into each adapted linear layer $W_0$, at the scale $s_k$ it was trained with~\cite{hu2022lora}; the update touches the text side and the image side, in dual and single blocks alike.

\subsection{Implementation Details}
\label{app:impl}
Names. The body uses three configurations: \emph{\method{}: Random Split only}, called the partition-only, content-agnostic or layout-free configuration in the notes below; \emph{\method{}: preview masks always}, also called the routed or forced-routed arm; and \emph{\method{}: full}, the Overlap Gate's per-image choice between the two. The Layout Preview is also called the probe, pass 1 or the 8-step pass, and its masks the routed masks.

\begin{table*}[!tbp]
  \caption{\textbf{Inference cost}. Every row above the rule was timed in
  one session on one NVIDIA RTX A6000 (48\,GB) at $512^2$, 28 steps, $K{=}2$, as the median of
  8 images after a discarded warm-up. \method{} (Random Split only) runs no probe; its $1.26\times$ cost
  over merging is the masked per-adapter application itself (mechanism: Sec.~\ref{app:impl}). Cost does not grow with the loaded pool
  (Sec.~\ref{app:prop1}); peak VRAM is ${\approx}36$GB throughout.
  Switch and Composite are from~\cite{zhong2024multi}. SSR-Merge's low
  cost accompanies the near-total segmentation-failure rate of
  Table~\ref{tab:oor} (Part~\ref{app:partE}) and is not an operating point.}
  \label{tab:efficiency}
  \centering
  \small
  \begin{tabular}{@{}lccc@{}}
    \toprule
    Method & s/img & vs.\ merge & fwd/step \\
    \midrule
    Linear ($1/K$) & 15.2 & 1.00$\times$ & 1 \\
    LoRA Switch & 17.9 & 1.18$\times$ & 1 \\
    LoRA Composite & 19.1 & 1.26$\times$ & $K$ \\
    \method{}: Random Split only & 19.1 & 1.26$\times$ & 1 \\
    \method{}: 8-step pass 1 & 23.6 & 1.55$\times$ & $0.3{+}1$ \\
    \midrule
    \multicolumn{4}{@{}l}{\emph{timed separately, own pipeline per prompt}} \\
    LoRAShop~\cite{dalva2025lorashop} & \multicolumn{2}{c}{208.8, released settings} & $K{+}1$/blk \\
    SSR-Merge~\cite{nagara2026ssrmerge} & \multicolumn{2}{c}{9.9, released settings} & 1 \\
    \bottomrule
  \end{tabular}
\end{table*}

\method{} wraps all 342 LoRA-adapted linear layers of FLUX.1-dev, every layer the adapter checkpoints target. Table~\ref{tab:efficiency} gives the measured cost. We timed every row in one session on one NVIDIA RTX A6000 (48\,GB) under Ubuntu Linux. Exact library versions ship with the released environment. The \CostProbe{} figure is $\CostProbeAbs/\CostLinAbs$ against linear merging. The partition-only configuration runs no probe and costs \CostLite{}. Running the same wrapper with its masks disabled returns the run to merging's cost on this clock. The overhead is therefore the masked per-adapter application at every adapted layer, not the interception itself. Merging applies one combined update. Exclusive routing applies $K$ separate ones. Weighing cost against identity, the Random Split only configuration is the recommended default; the preview's $1.55\times$ pays on overlapping and relational prompts (Table~\ref{tab:ablbody}, Sec.~\ref{app:extprompts}).

The partition-only configuration (the body's \method{}: Random Split only) differs from the probe mode in one line. The probe builds
$M_k$ from the pass-1 attention. The partition instead draws $\mathrm{owner}[i] \sim
\mathrm{Uniform}\{1..K\}$ independently for each image token $i$, once per
image with the image's own seed. The partition then sets $M_k[i] = \mathbf{1}[\mathrm{owner}[i]{=}k]$.
Text-token masks are unchanged. No probe pass runs, so no probe block, no
threshold $\tau$ and no pooling rule apply to it.

The main benchmark pools 28 prompts at 10 seeds each: 11 disjoint, 10 overlapping and 7 mixing. The confirmation cohort holds 20 prompts at 10 seeds each: 10 disjoint, 5 overlapping and 5 mixing. The broad cohort adds 30 cross-class prompts at 10 seeds each, naming the 21 adapters the suite leaves unseen.
Pass 1 records image-to-text attention at transformer block 14 (of 19 dual blocks), averaged over heads and all probe steps. The probe runs 8 steps unless stated.
Block 14 and $\tau{=}0.3$ are the screening-bench defaults, carried unchanged through every later cohort. The sweeps here are robustness checks, not selection.
The probe block is not a sensitive choice.
Repeating the suite with the probe at block 8 or block 18 changes the paired Seg DINO by $+0.011$ and $+0.022$ respectively, relative to block 14 ($n{=}84$ each). Any mid-depth block serves.
Per-concept maps pool the softmax rows over each concept's identifier-token columns. The maps are max-normalized and pass through $\sigma(10\,(x-0.3))$ before the winner-take-all comparison (Eq.~\ref{eq:maps}); the Overlap Gate's regions hold $90\%$ of each map's mass and its threshold is $\theta{=}0.9275$ (Eq.~\ref{eq:gate}), frozen on one main-benchmark seed before the held-out cohort was scored. Tokens whose best map value falls below $\tau{=}0.3$ revert to the base computation. All headline tables use this default. The sweep confirms $\tau$ needs no tuning ($+0.095$, $+0.106$, $+0.094$ at $0.3$, $0.5$, $0.7$), so we keep the pre-registered $0.3$.
The defaults also survive the port to a second backbone that loses identity under merging. On Qwen-Image, where linear merging keeps 66\% of the single-adapter lift, we keep the frozen defaults and run a one-factor sweep. Each arm changes exactly one setting (probe block or $\tau$), so nothing is tuned on the new backbone. $\tau$ is again insensitive across $0.3$--$0.7$. The block obeys the same mid-depth rule, with only a late block breaking it (Table~\ref{tab:generality}, bottom, Part~\ref{app:partC}).
What carries across backbones is the prescription, not a backbone-specific block number: read the joint attention at mid depth.
Timing behaves the same way. Injecting only late yields no identity ($-0.011$). The 8-step pass preserves the whole effect ($+0.098$ vs $+0.095$).
We find identifier spans by concatenation matching of tokenizer pieces against the trigger phrase. The span includes the adjacent class noun.
Masks live on the $32{\times}32$ packed-latent grid at $512^2$ and scale with the latent grid at other resolutions.
Text-token masks are built at the encoder's maximum length and cropped to the actual sequence.
We release code, adapter training configurations, evaluation prompts, and the evaluation stack.

\begin{table}[!htbp]
  \caption{\textbf{Merge-weight sweeps.} \emph{Top}: the common scalar $w$ ($K{=}2$, 28 prompts, 3 seeds) and a TIES-style merge at two strengths. Identity falls and collapse rises monotonically with $w$: no merge weight between $1/K$ and full strength escapes, and at $w{=}1.0$ Seg DINO is undefined because 67\% of images retain no segmentable subject. \emph{Bottom}: independent per-adapter weights $(w_1, w_2)$ on the confirmation cohort (20 prompts, 10 seeds), whole-image DINO beside Seg DINO: the best unequal pair stays below \method{}, and pairs whose weights sum past one collapse. IR was not scored for the TIES arms.}
  \label{tab:wsweep}
  \centering
  \small
  \begin{tabular}{@{}l@{\hspace{4pt}}c@{\hspace{4pt}}c@{\hspace{4pt}}c@{}}
    \toprule
    $w$ & Seg DINO$\uparrow$ & IR$\uparrow$ & seg-failure \\
    \midrule
    0.5 & .347 & $+0.23$ & 1\% \\
    0.6 & .271 & $-0.32$ & 2\% \\
    0.7 & .204 & $-0.81$ & 14\% \\
    0.8 & .155 & $-1.32$ & 29\% \\
    0.9 & .118 & $-1.77$ & 48\% \\
    1.0 & --- & $-2.0$ & 67\% \\
    TIES, $w{=}0.5$ & .058 & --- & 73\% \\
    TIES, $w{=}1.0$ & --- & --- & 100\% \\
    \midrule
    $(w_1, w_2)$ & Seg DINO$\uparrow$ & DINO$\uparrow$ & seg-failure \\
    \midrule
    $(0.5, 0.5)$, linear $1/K$ & .368 & .348 & 0\% \\
    $(0.8, 0.2)$ & .381 & .371 & 0.5\% \\
    $(0.7, 0.3)$ & .375 & .360 & 2\% \\
    $(0.3, 0.7)$ & .356 & .337 & 1\% \\
    $(0.2, 0.8)$ & .347 & .334 & 1\% \\
    $(0.5, 1.0)$ & .164 & .175 & 23\% \\
    $(1.0, 0.5)$ & .201 & .206 & 21\% \\
    \method{}, preview masks & \textbf{.452} & \textbf{.405} & 1\% \\
    \bottomrule
  \end{tabular}
\end{table}

A TIES-style merge collapses rather than resolves the conflict. $\TiesHalfFail$ of images have no locatable concept at $w{=}0.5$, and $\TiesFullFail$ at $w{=}1.0$ (Table~\ref{tab:wsweep}).
Main-suite generation runs at $512^2$ with 28 steps and guidance 3.5.
\subsection{Layout Preview Details}
\label{app:gate}
The pass-1 attention probe carries a predictive signal about final layout.
Read at individual attention heads, the attention mass of single heads predicts whether a concept will appear in the final linear render, with AUROC up to $0.762$. A calibrated combination of the three best heads reaches $0.806$ under cross-validation on the $K{=}3$ cohort. That figure selects the heads on the same cohort, so we also report the fully out-of-fold value. Each fold of a prompt-grouped split refits the standardization, the logistic weights and the decision threshold. The out-of-fold AUROC is $\GateAurocOof$. Flagged cases lose their concept $\GateOmFlagged$ of the time against $\GateOmUnflagged$ unflagged, a $\GateRiskRatio\times$ risk ratio over $\GateNn$ cases. The discrimination survives the out-of-fold refit.
Averaging over blocks destroys the signal ($0.624$), consistent with grounding being carried by a few specialized heads rather than by attention at large.
Labels are concept presence in the $K{=}3$ linear renders under CLIPSeg (presence threshold $0.5$, minimum foreground fraction $10^{-3}$). Features are per-head attention mass over each concept's entity-token columns, z-normalized. A logistic model combines them, with a fixed decision threshold of $0.714$ calibrated once on this cohort (absent-recall $91\%$).
Table~\ref{tab:triplet} gives the case-matched counterfactual built on this gate. For every prompt--seed--concept case in the $K{=}3$ cohort, the table joins the probe verdict with concept presence in the untreated linear render and in the routed render at the same seed. We label both arms identically.
Flagged cases left untreated lose their concept $\GateRiskRatio\times$ more often than unflagged ones under the out-of-fold refit (six times in-sample). The repair lands on exactly those cases. Their omission rate falls from $22.9\%$ to $9.4\%$, with 27 flagged concepts repaired against 4 regressions.
The probe flags 57\% of cases, of which $22.9\%$ lose their concept. The calibration buys recall (absent-recall $91\%$). The probe therefore misses few failures at a fixed small cost.
Three further observations belong here.
First, reseeding trajectories that the probe flags does not improve final identity ($+0.009$ mean, best-of-three seeds). The failure mode the probe predicts is one the router itself repairs, so the seed lottery has little left to fix.
Second, the probe remains informative after repair, since residual omissions concentrate in flagged cases ($9.4\%$ vs.\ $2.3\%$).
Third, the probe does not depend on reading the very configuration it repairs. Running pass~1 on the \emph{base} model, with all adapters disabled, and dispatching pass~2 unchanged still gains $+0.078$ Seg DINO over linear merging on the confirmation cohort ($n{=}198$). That base read is indistinguishable from reading the merged configuration ($-0.005$, $p{=}0.49$). The layout signal the probe uses is therefore a property of the prompt, not of the failed composition. Either read can serve as the default. We keep the merged read because it needs no adapter toggling between the passes. Using the probe to skip hopeless seeds before the full second pass is a natural efficiency application we leave to future work.

\begin{table}[!htbp]
\centering
\caption{\textbf{The probe flags the cases the router then repairs.} Case-matched counterfactual on the $K{=}3$ cohort, joining every prompt--seed--concept case with the early-attention probe's advance verdict, under identical seeds and identical presence labeling in both arms. The diagnosis holds on the untreated arm, where flagged concepts vanish six times more often under this in-sample fit and $\GateRiskRatio\times$ under the out-of-fold refit of Section~\ref{app:gate}, and routing rescues the cases the probe named.}
\label{tab:triplet}
\small
\begin{tabular}{lcc}
\toprule
Concept omission rate & linear & routed (ours) \\
\midrule
probe-flagged cases & $22.9\%$ & $\mathbf{9.4\%}$ \\
unflagged cases     & $3.8\%$  & $2.3\%$ \\
\bottomrule
\end{tabular}
\end{table}

\subsection{Externally Authored Prompt Templates}
\label{app:extprompts}
The suite's prompts are self-authored, so a cohort of externally authored phrasing tests whether the margin depends on that authorship.
Templates come from T2I-CompBench's official spatial and non-spatial categories~\cite{huang2023t2icompbench}. A deterministic rule, declared before measurement, instantiates the concepts: sorted round-robin pairs for the twelve spatial templates, and the bench's two animate subjects as agents for the agentive non-spatial templates. The cohort is 20 prompts at $K{=}2$, 10 fresh seeds, no curation.
Arms follow the main protocol, with the \method{}: full row assembled by the Overlap Gate's frozen threshold.
Paired per image ($n{=}200$), \method{} $-$ merging $= \DExtTplWhole$ whole-image DINO ($t{=}\TExtTplWhole$). CLIP-T rises $+.008$ ($p{<}.05$) rather than holding flat. On externally phrased relations, prompt fidelity moves with identity.
The routed layout is worth $\DExtTplRoutedVsLite$ over the Random Split here ($t{=}\TExtTplRoutedVsLite$), against $+.006$ pooled on the internal benchmark. Every external template names a spatial relation, which is the terrain the probe reads.
The margin does not depend on self-authored prompts. The margin widens on relation-dense external phrasing.

\subsection{Predictions Fixed Before Measuring}
\label{app:prereg}
A design note, written before the corresponding images were generated, backs
every claim in this paper that says a prediction preceded a measurement.
The notes state the manipulated variable, the controlled variables,
the prediction, and what would have counted as a refutation. The notes are
available from the authors on request. Three matter for the main text.

\textbf{The layout-free variant.} The note was written before the arm was
generated. If the Random Split only configuration matches the preview masks on the main benchmark,
the paper reports the Random Split only configuration as the recommended default and
the preview masks as the configuration that pays for itself on overlapping compositions.
The variant did match. The gate goes one step further and lets the
probe's diagnostic make the choice per prompt. That promotion was
pre-registered in its own design note, calibrated on the main benchmark, and
validated out of sample on the confirmation cohort (Table~\ref{tab:main}).
The test behaves as designed. Over the pooled 58-prompt suite (main benchmark and broad cohort), the rule keeps the routed masks on $72\%$ of overlapping images and splits evenly on disjoint ones ($50\%$). The rule falls back on $84\%$ of mixing images, where the maps collide on one object.
The overlap-scenario margin quoted in the body ($+0.039$) is a forced-arm comparison: routed versus random over every overlapping image. The comparison involves no adaptive selection.
Against the forced Layout-Preview arm, the Overlap Gate's per-image assembly is indistinguishable over the pooled 58-prompt suite ($-0.0001$ whole-image DINO, $t{=}{-}0.03$, $n{=}580$). The probe runs either way, so both configurations cost $1.55\times$ merging (Table~\ref{tab:efficiency}). What the Overlap Gate buys is the fallback on mixing prompts, where forcing the Layout Preview's masks pays $-0.009$ against the Random Split. A user who skips the probe entirely has the Random Split only configuration at $1.26\times$.

\textbf{The broad-concept cohort.} The note was written before generation.
The manipulated variable is which concepts the prompts name. Everything else
is copied from the confirmation cohort, and a null result is printed rather
than dropped.

\textbf{The high-$K$ ceiling.} The note was written before the measurement.
If restricting the comparison to images in which every subject is present
restores the margin over the base model, the parity is a layout ceiling.
If the restriction does not restore the margin, the limit is ours and we say
so. The restriction did not restore the margin, and Section~\ref{app:kceiling}
says so.

\section{Statistics, Controls, and Judges}
\label{app:partB}
This part backs every number the main text quotes: per-image paired statistics, controls on the identity claim, the judge protocols, and two bit-identical verification checks.

\subsection{Statistical Details}
\label{app:stats}
Table~\ref{tab:stats}, split over two parts, collects the per-image paired statistics behind the comparisons the main text quotes as effect sizes: headline comparisons in the first part, ablations and controls in the second.
The recovery percentages in the main text are whole-image DINO on the confirmation cohort: \method{} minus the reference, divided by the single-adapter upper bound minus the same reference, with the reference either base or linear merging. The upper bound is the $K{=}1$ cohort matched to the confirmation prompts, $\KoneCeilConfirm$ whole-image DINO ($\KoneCeilConfirmSeg$ Seg DINO): every subject rendered alone with its adapter at native scale (``A photo of $\langle$subject$\rangle$'', 10 seeds, 30 subjects, 300 images), each prompt's bound being the mean over its subjects, averaged over the cohort's prompts; the same cohort gives the single-adapter row of Table~\ref{tab:main}. Paired per image over that cohort, the adapters lift Seg DINO by $\KoneLiftSeg$ over the adapter-free base on the same prompts ($n{=}\KoneLiftNn$) and whole-image DINO by $+.236$ ($n{=}300$).
All comparisons are paired on identical seeds, and all $p$ values are two-sided. The segmentation-gated metrics drop, pairwise, every image in which CLIPSeg returns no region for a prompted concept. The whole-image metric never drops an image.
The table's last column applies a Holm step-down correction across its entire family of paired comparisons. Every margin the paper's conclusions rest on, against merging, Switch, Composite and base on every cohort, survives the family-wise adjustment. The comparisons the text reports as parity remain parity under the adjustment.

\begin{table*}[!tbp]
  \caption{\textbf{Per-image paired statistics behind every number quoted in the body}, generated from the same evaluation files as the body macros. Each row names its metric and cohort. $\Delta$ is the paired mean difference, $n$ counts paired images, $p$ is two-sided; margins in the text are computed before rounding. Holm $p$ is the step-down family-wise adjusted value over one family spanning both parts of this table.}
  \label{tab:stats}
  \centering
  \footnotesize
  \begin{tabular*}{\textwidth}{@{\extracolsep{\fill}}lllc@{\hspace{5pt}}c@{\hspace{5pt}}c@{\hspace{5pt}}l@{\hspace{5pt}}c@{}}
    \toprule
    Comparison & Metric & Cohort & $\Delta$ & $n$ & $t$ & $p$ & Holm $p$ \\
    \midrule
    \multicolumn{8}{@{}l}{\textit{Testbed (Section 3)}} \\
    lightly trained, $K{=}1$ lift over base & Seg DINO & K=1 old set & $+0.018$ & 101 & --- & $.10$ & --- \\
    fully trained, $K{=}1$ lift over base & Seg DINO & K=1 (30 subj.) & $+0.198$ & 259 & $10.67$ & $3{\times}10^{-22}$ & --- \\
    fully trained, merged at $1/K$ & Seg DINO & 28p & $+0.015$ & 280 & --- & $.14$ & --- \\
    fully trained, merged at $1/K$ & ImageReward & 28p & $-0.385$ & 280 & --- & $<10^{-4}$ & --- \\
    \midrule
    \multicolumn{8}{@{}l}{\textit{Pooled 58-prompt suite}} \\
    \method{} $-$ linear ($1/K$) & DINO & 58p pooled & $+.0393$ & 580 & $+9.56$ & $3{\times}10^{-20}$ & $2{\times}10^{-18}$ \\
    \method{} $-$ LoRA Switch & DINO & 58p pooled & $+.0326$ & 580 & $+7.94$ & $1{\times}10^{-14}$ & $5{\times}10^{-13}$ \\
    \method{} $-$ LoRA Composite & DINO & 58p pooled & $+.0313$ & 580 & $+8.88$ & $8{\times}10^{-18}$ & $4{\times}10^{-16}$ \\
    \method{} $-$ base & DINO & 58p pooled & $+.0842$ & 580 & $+15.51$ & $1{\times}10^{-45}$ & $8{\times}10^{-44}$ \\
    preview masks always $-$ Random Split & DINO & 58p pooled & $+.0059$ & 580 & $+2.13$ & $.034$ & $.372$ \\
    Random Split only $-$ linear & DINO & 58p pooled & $+.0334$ & 580 & $+9.17$ & $9{\times}10^{-19}$ & $4{\times}10^{-17}$ \\
    \method{} $-$ linear & DINO & 58p minus mixing & $+.0449$ & 440 & $+9.92$ & --- & --- \\
    \method{} $-$ LoRA Switch & DINO & 58p minus mixing & $+.0365$ & 440 & $+8.38$ & --- & --- \\
    \midrule
    \multicolumn{8}{@{}l}{\textit{Main 28-prompt suite}} \\
    \method{} $-$ linear & Seg DINO & 28p & $+.0678$ & 280 & $+7.70$ & $2{\times}10^{-13}$ & $1{\times}10^{-11}$ \\
    \method{} $-$ base & Seg DINO & 28p & $+.0823$ & 280 & $+7.58$ & $5{\times}10^{-13}$ & $2{\times}10^{-11}$ \\
    \method{} $-$ LoRA Switch & Seg DINO & 28p & $+.0527$ & 278 & $+5.65$ & $4{\times}10^{-8}$ & $1{\times}10^{-6}$ \\
    \method{} $-$ LoRA Composite & Seg DINO & 28p & $+.0626$ & 280 & $+7.42$ & $1{\times}10^{-12}$ & $6{\times}10^{-11}$ \\
    attribute mixing: \method{} $-$ linear & DINO & 28p mixing & $+.0137$ & 70 & $+1.05$ & $.297$ & $1.000$ \\
    \midrule
    \multicolumn{8}{@{}l}{\textit{Pre-registered confirmation cohort}} \\
    \method{} $-$ linear & Seg DINO & confirm & $+.0836$ & 198 & $+8.43$ & $7{\times}10^{-15}$ & $3{\times}10^{-13}$ \\
    \method{} $-$ LoRA Switch & Seg DINO & confirm & $+.0636$ & 197 & $+6.11$ & $5{\times}10^{-9}$ & $2{\times}10^{-7}$ \\
    \method{} $-$ linear & DINO & confirm & $+.0573$ & 200 & $+7.38$ & $4{\times}10^{-12}$ & $2{\times}10^{-10}$ \\
    \method{} $-$ LoRA Switch & DINO & confirm & $+.0532$ & 200 & $+6.95$ & $5{\times}10^{-11}$ & $2{\times}10^{-9}$ \\
    attribute mixing: \method{} $-$ linear & DINO & confirm mixing & $+.0352$ & 50 & $+1.99$ & $.053$ & $.473$ \\
    \midrule
    \multicolumn{8}{@{}l}{\textit{Generalization tests}} \\
    fresh prompts: \method{} $-$ linear & DINO & fresh-prompt & $+.0488$ & 200 & $+7.40$ & $4{\times}10^{-12}$ & $1{\times}10^{-10}$ \\
    overlap-only: \method{} $-$ linear & DINO & ov6 & $+.0950$ & 60 & $+8.99$ & $1{\times}10^{-12}$ & $5{\times}10^{-11}$ \\
    external templates: \method{} $-$ linear & DINO & ext-templ & $+.0763$ & 200 & $+11.73$ & $2{\times}10^{-24}$ & $9{\times}10^{-23}$ \\
    ext.\ templates: Layout Preview $-$ Random Split & DINO & ext-templ & $+.0356$ & 200 & $+7.54$ & $2{\times}10^{-12}$ & $6{\times}10^{-11}$ \\
    broad concepts: \method{} $-$ linear & DINO & broad30 & $+.0340$ & 300 & $+6.01$ & $5{\times}10^{-9}$ & $2{\times}10^{-7}$ \\
    broad concepts: \method{} $-$ LoRA Switch & DINO & broad30 & $+.0212$ & 300 & $+4.30$ & $2{\times}10^{-5}$ & $5{\times}10^{-4}$ \\
    broad concepts: \method{} $-$ base & DINO & broad30 & $+.0823$ & 300 & $+11.23$ & $1{\times}10^{-24}$ & $6{\times}10^{-23}$ \\
    attribute mixing: \method{} $-$ linear & DINO & broad30 & $+.0301$ & 70 & $+2.28$ & $.026$ & $.312$ \\
    SD3.5-large: \method{} $-$ linear & DINO & confirm-L & $-.0395$ & 150 & $-4.87$ & $3{\times}10^{-6}$ & $6{\times}10^{-5}$ \\
    \midrule
    \multicolumn{8}{@{}l}{\textit{External adapter cohort (baselines with official code)}} \\
    \method{} $-$ linear & DINO & extS & $+.0656$ & 160 & $+9.38$ & $7{\times}10^{-17}$ & $3{\times}10^{-15}$ \\
    \method{} $-$ LoRA Switch & DINO & extS & $+.0818$ & 160 & $+10.97$ & $3{\times}10^{-21}$ & $2{\times}10^{-19}$ \\
    LoRAShop (official HPs) $-$ \method{} & DINO & extS & $-.1744$ & 160 & $-18.28$ & $6{\times}10^{-41}$ & $4{\times}10^{-39}$ \\
    LoRAShop (matched sampler) $-$ \method{} & DINO & extS & $-.1803$ & 160 & $-21.11$ & $6{\times}10^{-48}$ & $3{\times}10^{-46}$ \\
    SSR-Merge $-$ \method{} & DINO & extS & $-.1051$ & 160 & $-8.75$ & $3{\times}10^{-15}$ & $1{\times}10^{-13}$ \\
    LoRAShop (official HPs) $-$ linear & DINO & extS & $-.1088$ & 160 & $-12.42$ & $3{\times}10^{-25}$ & $2{\times}10^{-23}$ \\
    SSR-Merge $-$ linear & DINO & extS & $-.0396$ & 160 & $-2.84$ & $.005$ & $.072$ \\
    \midrule
    \multicolumn{8}{@{}l}{\textit{Mixing expansion cohort (15 fresh fusion prompts)}} \\
    \method{} $-$ linear & DINO & mixexp & $+.0213$ & 150 & $+2.88$ & $.005$ & $.072$ \\
    Random Split only $-$ linear & DINO & mixexp & $+.0261$ & 150 & $+3.67$ & $3{\times}10^{-4}$ & $.006$ \\
    \method{} $-$ Random Split only & DINO & mixexp & $-.0047$ & 150 & $-0.91$ & $.363$ & $1.000$ \\
    \bottomrule
  \end{tabular*}
\end{table*}

\begin{table*}[!tbp]
  \ContinuedFloat
  \caption{\textbf{Per-image paired statistics (continued): ablations and controls.} Same protocol and conventions as the first part; Holm $p$ is adjusted over the single family spanning both parts.}
  \label{tab:stats2}
  \centering
  \footnotesize
  \begin{tabular*}{\textwidth}{@{\extracolsep{\fill}}lllc@{\hspace{5pt}}c@{\hspace{5pt}}c@{\hspace{5pt}}l@{\hspace{5pt}}c@{}}
    \toprule
    Comparison & Metric & Cohort & $\Delta$ & $n$ & $t$ & $p$ & Holm $p$ \\
    \midrule
    \multicolumn{8}{@{}l}{\textit{External 16-adapter cohort, Stage B (18 pairs)}} \\
    \method{} $-$ linear & DINO & ext20B & $+.0339$ & 180 & $+7.49$ & $3{\times}10^{-12}$ & $1{\times}10^{-10}$ \\
    LoRAShop (matched) $-$ linear & DINO & ext20B & $+.0014$ & 180 & $+0.23$ & $.815$ & $1.000$ \\
    LoRAShop (matched) $-$ \method{} & DINO & ext20B & $-.0325$ & 180 & $-5.46$ & $2{\times}10^{-7}$ & $4{\times}10^{-6}$ \\
    SSR-Merge $-$ \method{} & DINO & ext20B & $-.2217$ & 180 & $-16.25$ & $5{\times}10^{-37}$ & $3{\times}10^{-35}$ \\
    \midrule
    \multicolumn{8}{@{}l}{\textit{Crossover: mask source $\times$ operator level (21 spatial prompts)}} \\
    their masks $\to$ our rule $-$ \method{} & DINO & xover & $+.0092$ & 210 & $+2.38$ & $.018$ & $.234$ \\
    their masks $\to$ our rule $-$ LoRAShop & DINO & xover & $+.2441$ & 210 & $+27.07$ & $3{\times}10^{-70}$ & $2{\times}10^{-68}$ \\
    our masks $\to$ their blend $-$ LoRAShop & DINO & xover & $-.0194$ & 210 & $-6.47$ & $7{\times}10^{-10}$ & $2{\times}10^{-8}$ \\
    \midrule
    \multicolumn{8}{@{}l}{\textit{Factorial: assignment $\times$ scale (vs.\ linear)}} \\
    exclusive, native scale & DINO & confirm & $+.0573$ & 200 & $+7.38$ & $4{\times}10^{-12}$ & $2{\times}10^{-10}$ \\
    exclusive, $1/K$ scale & DINO & confirm & $+.0111$ & 200 & $+1.35$ & $.179$ & $1.000$ \\
    soft, native scale & DINO & confirm & $-.0490$ & 200 & $-5.50$ & $1{\times}10^{-7}$ & $3{\times}10^{-6}$ \\
    soft, $1/K$ scale & DINO & confirm & $+.0156$ & 200 & $+2.03$ & $.044$ & $.441$ \\
    normalized soft (matched injection) & DINO & confirm & $+.0385$ & 200 & $+5.45$ & $1{\times}10^{-7}$ & $4{\times}10^{-6}$ \\
    \midrule
    \multicolumn{8}{@{}l}{\textit{Cutting the binding (vs.\ full method / linear)}} \\
    token-to-concept off $-$ \method{} & DINO & confirm & $-.0233$ & 200 & $-4.00$ & $9{\times}10^{-5}$ & $.002$ \\
    token-to-concept off $-$ linear & DINO & confirm & $+.0339$ & 200 & $+4.27$ & $3{\times}10^{-5}$ & $6{\times}10^{-4}$ \\
    concept-to-space off $-$ \method{} & DINO & confirm & $-.0822$ & 200 & $-10.59$ & $5{\times}10^{-21}$ & $2{\times}10^{-19}$ \\
    concept-to-space off $-$ linear & DINO & confirm & $-.0250$ & 200 & $-2.88$ & $.004$ & $.072$ \\
    concept-to-space off $-$ base & DINO & confirm & $+.0350$ & 200 & $+6.83$ & $1{\times}10^{-10}$ & $3{\times}10^{-9}$ \\
    text/image sides swapped $-$ \method{} & DINO & confirm & $-.0473$ & 200 & $-5.93$ & $1{\times}10^{-8}$ & $4{\times}10^{-7}$ \\
    text/image sides swapped $-$ linear & DINO & confirm & $+.0100$ & 200 & $+1.29$ & $.197$ & $1.000$ \\
    \midrule
    \multicolumn{8}{@{}l}{\textit{Overlap Gate selection (pooled 58p)}} \\
    \method{}: full $-$ linear & DINO & 58p pooled & $+.0392$ & 580 & $+10.21$ & $1{\times}10^{-22}$ & $7{\times}10^{-21}$ \\
    \method{}: full $-$ Random Split & DINO & 58p pooled & $+.0059$ & 580 & $+3.25$ & $.001$ & $.021$ \\
    \method{}: full $-$ forced routed & DINO & 58p pooled & $-.0001$ & 580 & $-0.03$ & $.973$ & $1.000$ \\
    \midrule
    \multicolumn{8}{@{}l}{\textit{Layout worth (vs.\ random assignment)}} \\
    disjoint & DINO & confirm disjoint & $+.0053$ & 100 & $+0.72$ & $.470$ & $1.000$ \\
    overlapping & DINO & confirm overlap & $+.0390$ & 50 & $+4.92$ & $1{\times}10^{-5}$ & $2{\times}10^{-4}$ \\
    attribute mixing & DINO & confirm mixing & $-.0085$ & 50 & $-0.75$ & $.458$ & $1.000$ \\
    \midrule
    \multicolumn{8}{@{}l}{\textit{Identity control: own $-$ same-class cross reference}} \\
    \method{} & DINO own$-$cross & confirm subset & $+.0687$ & 70 & --- & --- & --- \\
    linear & DINO own$-$cross & confirm subset & $+.0606$ & 70 & --- & --- & --- \\
    base & DINO own$-$cross & confirm subset & $+.0345$ & 70 & --- & --- & --- \\
    \bottomrule
  \end{tabular*}
\end{table*}

\paragraph{Prompt-level reanalysis.}
Per-image paired tests treat images as independent, but images share prompts and concept pairs.
As a conservative check we aggregate to prompt means (one paired difference per prompt) and re-test.
All headline comparisons survive. The confirmation cohort gains $+0.083$ (prompt-level SD $0.037$ against a per-image SD of $0.140$, $n{=}20$ prompts, $t{=}10.1$, $p{=}4{\times}10^{-9}$). The fresh-prompt cohort gains $+0.075$ ($p{=}3{\times}10^{-4}$). The main benchmark gains $+0.068$ vs.\ linear ($p{=}2{\times}10^{-4}$), $+0.052$ vs.\ LoRA Switch ($p{=}3{\times}10^{-3}$), and $+0.063$ vs.\ LoRA Composite ($p{=}5{\times}10^{-4}$). The Qwen-Image confirmation gains $+0.071$ ($p{=}5{\times}10^{-5}$).
On the confirmation cohort, whose mixing prompts are the ones the main text reports, the attribute-mixing gains survive this aggregation ($\DCfMixFmoeVsLin$ Seg DINO per image, $p{=}0.013$ over $n{=}5$ prompts). On the 28-prompt main benchmark the same gains do not (Flux $+0.028$, $p{=}0.42$, $n{=}7$ prompts, and Qwen $+0.040$, $p{=}0.11$, $n{=}10$).
The harshest pooling answers the cohort question outright. Pooling every attribute-mixing prompt of every cohort, screening, confirmation, and the fusion expansion below (34 prompts, $n{=}340$ paired images), gives \method{} $-$ linear $= +0.024$ per image ($t{=}4.18$, $p{=}4{\times}10^{-5}$) and $+0.024$ at prompt level ($t{=}3.13$, $p{=}0.004$). The direction is consistent in every cohort.
A 15-prompt fusion cohort settles the tension. We fixed the cohort's analysis plan and a bidirectional decision rule before generation and kept them with the experiment records. We pre-committed to scope down the paper's mixing claim on a significantly negative result. The cohort gives \method{} $-$ linear $= \DMixexpFmoeVsLin$ ($p{=}\PMixexpFmoeVsLin$, $n{=}\NnMixexpFmoeVsLin$) and Random Split only $-$ linear $= \DMixexpLiteVsLin$, direction-consistent with both earlier cohorts.
These are all the mixing cohorts run: the suite's screening and confirmation subsets and this single expansion. None was discarded.
A registry of every generated cohort of every scenario, kept with the experiment records, makes the same no-discard check possible paper-wide.

\subsection{Controls on the Identity Claim}
\label{app:controls}
A reference-similarity metric can be satisfied in ways that have nothing to do with composition, so we rule out each in turn.

\paragraph{The subject-swap control.}
If whole-image DINO merely rewarded undiluted update magnitude, the pairing between subjects and adapters would not matter.
We derange the pairing: the same exclusive masks, native scale, prompts and seeds, with each identifier span routed to the \emph{other} subject's adapter.
The gain collapses to merging's level: $0.355$ whole-image DINO against \method{}'s $0.405$ ($-0.050$ paired, $t{=}{-}6.0$, $n{=}200$) and merging's $0.348$ ($+0.007$, $t{=}0.9$, n.s.).
The same machinery with the wrong binding buys nothing. The identity gain therefore rides the correct token-to-adapter binding, not the preserved magnitude.

\paragraph{Routing moves subjects less than a new seed does.}
For every prompted subject we locate its CLIPSeg centroid in the routed render and in the base render at the same seed and report the shift as a percentage of the image width; the reference is the shift between two base renders at different seeds. The median shift under \method{} is $5.8\%$ against $6.6\%$ for a new seed on the main benchmark, and $5.3\%$ against $6.9\%$ on the held-out cohort. Table~\ref{tab:layout} scores left/right relations directly: \method{} $71\%$, merging $69\%$, LoRAShop $21\%$, and the adapter-free base $77\%$ of held-out images. The placement claim of the main text is this measured effect in the tested settings, not a statement about the architecture.

\paragraph{References follow the standard DreamBooth protocol.}
The scoring references are the subject's photographs, as in DreamBooth-style evaluation generally. Held-out photographs of these subjects do not exist, so the cross-subject control below takes that role.
A similarity metric alone cannot distinguish identity preservation from reproduction of a training photo. The two checks below close that gap.

\paragraph{The adapters are not reproducing those images.}
We generate at $K{=}1$ into four contexts no adapter saw during training: a snowy mountain road at dawn, a swimming pool, a museum staircase, and neon signs at night. We score each output against that adapter's own training images with DINOv2 and read the score between two anchors. The base model on the same prompt fixes how similar any plausible image of the class already is. The training images compared with each other fix what the same subject scores. The base model sits at $0.419$ and the training images at $0.869$. Our adapters reach $0.471$, which is $11.6\%$ of the way from the first anchor to the second. Reproduction would sit near the upper anchor.
The comparison is a purity check, and low is the desired reading. The check measures similarity to the \emph{training photos} in novel scenes, not identity quality, which the paper scores against reference photographs throughout.

\paragraph{The metric rewards the subject, not the class.}
If whole-image DINO were rewarding regression toward training-style photos, an output would score as well against a \emph{different} subject of the same class as against its own.
We re-score every confirmation image against same-class partner concepts' references (7 of 20 prompts have full same-class coverage, $n{=}70$ per arm; the rest are dropped and counted).
Own-reference scores exceed cross-reference scores by $\XsGapFmoe$ on our arm ($\XsOwnFmoe$ vs.\ $\XsCrossFmoe$), by $\XsGapLin$ under merging, and by $\XsGapBase$ for the base model.
The ordering matters. Style or background regression would inflate own and cross together. Such regression could not make routed outputs \emph{more} subject-discriminative than merged ones.

\paragraph{The segmentation gate does not select for the method.}
Seg DINO drops an image pair when either arm's CLIPSeg region is empty, so differing failure rates could in principle shape the retained set.
On the main benchmark no image is dropped at all (0 of 280 per arm).
On the confirmation cohort the dropped images belong to \emph{our} arm (2 of 200, against 0 for merging), so the drop rule ran against us. Re-scoring with every dropped image assigned the worst-case value of $0$ moves \method{} $-$ merging from $+0.084$ to $+0.080$ ($t{=}7.9$, $n{=}200$). The re-scoring leaves every reported sign and ordering unchanged.
For the one baseline with mass failures, worst-case scoring widens the margin ($+0.391$ to $+0.424$ against LoRAShop) rather than shrinking it.
The headline whole-image metric never segments or excludes anything in the first place.

\paragraph{Exclusive routing does not collapse output diversity.}
A method could raise reference similarity by producing nearly the same image for every seed. We measure the mean pairwise DINOv2 distance between the ten seeds of each prompt. \method{} reaches $0.460$ against $0.382$ for the base model, so the routed outputs are \emph{more} varied than not composing at all. Linear merging scores highest at $0.585$. We read that score as merging's outputs failing in different ways rather than as useful variation.

\subsection{MLLM Judge Protocol}
\label{app:judge}
The panel scores \emph{absolute} per-concept Concept Preservation under the official DreamBench++ protocol~\cite{peng2024dreambench}. The setup uses the officially pinned judge (gpt-4o-2024-05-13), temperature $1$, and the verbatim scoring rubric and output format. References come first and the generated image last, at $512^2$ high detail, with method names hidden and arms interleaved.
The one documented adaptation is multi-subject decomposition (one indexed reference per concept, per-concept $0$--$4$ scores), since the official protocol scores a single subject.
A second, cross-vendor judge (claude-sonnet-5) repeats every judgment under the identical protocol.
The two judges differ in calibration (the second scores stricter) yet agree on every reported ordering. Per-image CP$_\text{mean}$ correlates at $r{=}0.73$ across 1{,}830 judgments (linear-weighted $\kappa{=}0.47$).
On the confirmation matrix both judges rank \method{} first: CP$_\text{mean}$ $2.07$ against Switch $1.80$, Composite $1.76$, and merging $1.61$ (\method{} $-$ merging $= +0.46$, sign test $p{=}3{\times}10^{-6}$; $-$ Switch $= +0.27$, Wilcoxon $p{=}0.005$).
Pooled over all 27 attribute-mixing prompts (screening, confirmation, and the pre-registered fusion expansion; $n{=}270$), the panel prefers \method{} over merging by $+0.37$ CP ($143$W$/60$L$/67$T, $p{=}5{\times}10^{-9}$). The routed mode matches the content-agnostic one under the judge ($\Delta{=}0.03$, $p{=}0.76$).
Per image we aggregate to CP$_\text{mean}$ and CP$_\text{min}$ (the worst-preserved concept); \method{} leads on both.

\subsection{Bit-Identical Verification of Pool Invariance}
\label{app:prop1}
The claim is that adapters the prompt never names change nothing. We test the
claim as an identity between files, not as a similarity between scores. We
generate two runs from the same script, seeds and prompts. One run loads the
entire 30-adapter pool into the transformer before generating. The other loads
only the adapters each prompt names. Ten prompt groups at three seeds give 30
image pairs. We compare the pairs as raw PNG pixel arrays. All 30 pairs have a
maximum absolute per-pixel difference of exactly zero. We run the check with
the generator's warm-up pass enabled. Without the warm-up, the first
generation after a fresh process start differs in the last bits from later
ones, for reasons unrelated to the pool. That difference would mask the
property under test rather than reveal a violation of it.

\subsection{What the Null Control Caught}
\label{app:nullctl}
The null control requires the full routing machinery, run with its effect
zeroed, to reproduce the baseline image byte for byte. The control is cheap
and not decorative. The control failed three times during development, each
time on a bug that a metric comparison would have absorbed as noise. The first
bug was a PEFT adapter-scale default that applied $\alpha/r$ where the
checkpoint carried no $\alpha$, so every adapter ran at the wrong strength.
The second was a disable path that left PEFT's internal disable flag set for
the remainder of a run, silently turning off native LoRA after the first
prompt. The third was a mask cache that survived across prompts, so one
prompt's layout was applied to the next. The byte comparison found each bug.
None of them changed the aggregate score enough to be noticed otherwise.

\section{Mechanism Analyses}
\label{app:partC}
This part traces the mechanism: the autopsy arms, delta alignment and magnitude, the training-length axis, the native-resolution check, and which mask half buys which failure.

\subsection{Autopsy Arm Details}
\label{app:autopsy}
Table~\ref{tab:autopsy} lists the per-arm outcome of every routing intervention in the autopsy, with the metric each arm was tuned on and the cohort size.

\begin{table*}[!htbp]
  \caption{\textbf{Autopsy arms}, each paired against linear merging. Five were re-run on the confirmation cohort at its own prompts, seeds and scale and are reported there on Seg DINO; the remainder give the screening-cohort result that retired them, on the metric that arm was built to move. None survives.}
  \label{tab:autopsy}
  \centering
  \small
  \begin{tabular}{@{}llcc@{}}
    \toprule
    Arm & Metric & Effect & $n$ \\
    \midrule
    (a) K/V routing, block 14      & IR       & $+0.008$ & 90 \\
    (b) K/V routing, all blocks    & Seg DINO  & \DApowKvall & \NnApowKvall \\
    (c) time-ramped V blending     & IR       & noise-level & 45/arm \\
    (d) head-noun re-targeting     & Seg DINO  & \DApowHeadnoun & \NnApowHeadnoun \\
    (e) spatial delta gating       & Seg DINO  & \DApowSpatial & \NnApowSpatial \\
    (f) block sweep (b8/b18/multi) & IR       & tie ($0.407$--$0.410$) & 45/arm \\
    (f') attention-logit bias, re-run at $w{=}1/K$ & Seg DINO  & \DApowBias & \NnApowBias \\
    (g) hard cross-concept block   & Seg DINO  & \DApowHardblock & \NnApowHardblock \\
    \bottomrule
  \end{tabular}
\end{table*}

\subsection{Delta Alignment and Delta Magnitude}
\label{app:align}
\label{app:strength_align}
Alignment depends on which two adapters are composed, so the cross-backbone probe holds the \emph{adapter pair} fixed and varies only the backbone. The probe runs the same two pairs (car/car and cat/dog) on all three backbones, always on the adapters used in that backbone's own experiments.
Paired this way, the ordering is strict on both pairs. The car pair gives $0.295$ on FLUX.1-dev, $0.261$ on Qwen-Image and $0.102$ on SD3.5. The cat/dog pair gives $0.248$, $0.190$ and $0.095$. Both orderings match the pathology ordering exactly.
Alignment varies with the adapter pair as well as the backbone, so a single backbone-level number is an incomplete summary. The census below measures alignment on every pair.
Magnitude is the second quantity, the one training length controls.
We hold the backbone fixed and vary only training length, over a wider pair set that also includes cross-class pairs (car/cat, car/dog, cat/dog, hence the lower absolute cosines in Table~\ref{tab:strength_align}). Per-delta magnitude grows $2.5\times$ from 500 to 1500 steps while cosine over that pair set drifts down. The merging failure tracks the magnitude.

\begin{table}[t]
\centering
\caption{\textbf{Training length moves magnitude, and magnitude tracks the failure.} Within-backbone control on FLUX.1-dev, over a fixed set of three concept pairs, varying only training length. As adapters train longer, per-delta magnitude grows $2.5\times$ and the relative co-injection into the shared stream rises monotonically, tracking the pathology. Cosine over this pair set drifts down over the same range, so within a backbone it is the injected magnitude, not the alignment, that moves with training. The absolute cosines here sit below the cross-backbone probe above because this pair set also includes cross-class pairs.}
\label{tab:strength_align}
\small
\begin{tabular}{@{}l@{\hspace{4pt}}c@{\hspace{4pt}}c@{\hspace{4pt}}c@{\hspace{4pt}}c@{}}
\toprule
training & mean $\|\Delta\|$ & rel.\ inject. & $\cos(\Delta_1,\Delta_2)$ & merging \\
\midrule
500  & $0.29$ & $0.0052$ & $0.30$ & inert \\
1000 & $0.51$ & $0.0081$ & $0.24$ & onset \\
1500 & $0.70$ & $0.0109$ & $0.20$ & collapse \\
\bottomrule
\end{tabular}
\end{table}

Reaching that magnitude is not a tuning choice aimed at merging. That magnitude is where single-subject fidelity lives (the $K{=}1$ lift of Section~\ref{sec:catch22}). Section~\ref{app:prevalence} places the resulting update magnitudes in the central band of the most-downloaded public releases.
Within a backbone, magnitude rather than alignment therefore moves with training.

\paragraph{Update budget.}
Table~\ref{tab:budget} scales every update to a budget $b$ and crosses it with the assignment rule on the confirmation cohort. Exclusive assignment at the native scale ($b{=}1$) is the best cell; normalized soft routing also clears merging at $b{=}1$, so exclusivity is the best-performing choice rather than a necessity, and both rules lose above the native scale.
Orthogonalizing the two updates before summing them, instead of routing them, stays at merging: $\DOrthoVsLin$ Seg DINO against linear on the same cohort ($p{=}\POrthoVsLin$, $n{=}\NnOrthoVsLin$).
\begin{table}[!htbp]
  \caption{\textbf{Update budget.} Whole-image DINO against linear merging, confirmation cohort, every update scaled to budget $b$.}
  \label{tab:budget}
  \centering\small
  \begin{tabular}{@{}lccc@{}}
    \toprule
    budget $b$ & $0.5$ & $1$ (native) & $1.5$ \\
    \midrule
    exclusive & $+.011$ & $+.057$ & $-.023$ \\
    normalized soft & $-.003$ & $+.038$ & $-.005$ \\
    \bottomrule
  \end{tabular}
\end{table}
Injected magnitude on its own is nonetheless not the trigger. SD3.5 injects $2.5\times$ more delta relative to its base activations than FLUX ($0.0278$ vs.\ $0.0109$) and still merges safely. That contrast is the sharpest evidence that the mechanism is directional rather than a matter of how much is added.
The routing pass is not what costs the method on this backbone either. On SD3.5-medium, the probe-free partition-only configuration scores $-0.042$ whole-image DINO against merging on the same confirmation cohort, alongside $-0.034$ for the full method (Table~\ref{tab:generality}). The deficit therefore comes from exclusive partitioning itself.
Where updates barely interfere, merging loses nothing and withholding adapters from tokens only removes signal. The directional account predicts that outcome as well.

\paragraph{The family diagnostic.}
The quantity is the shared-token delta cosine. An 8-step probe with hooks on every adapted layer records the cosine, at about ten seconds per pair. The diagnostic is not a weights-only computation.
A census over every pair of our thirty FLUX adapters (435 pairs) puts them at $0.111$--$0.437$ (median $0.197$; same-class mean $0.272$, cross-class $0.196$). That range sits strictly above every SD3.5 pair we measure ($\le 0.102$). The family ordering matches the pathology on every backbone (Table~\ref{tab:generality}): FLUX and Qwen-Image break under merging, SD3.5 does not, and ComposLoRA's community adapters at $0.00$--$0.05$ merge safely.
The cosine's unit of prediction is the family, not the pair. The sixteen third-party adapters' 18 held-out pairs sit at $0.001$--$0.076$, in the range where SD3.5 merges safely, yet routing still gains $\DExtBFmoeVsLin$ there (Table~\ref{tab:ext20}). A low pairwise cosine on a FLUX-family backbone therefore does not license merging.
We therefore read the family diagnostic at the family level, where its verdict matches every measured outcome, and leave a per-pair rule to future work.
The bands are descriptive, fixed by the backbones we measured. The bands are not a pre-registered prediction.
The census itself is the ex-ante check a practitioner runs, and it needs only the released attention probe.
On a new backbone family, probe a handful of shared-token adapter pairs and read the family median.
A median in the measured FLUX band predicts a routing gain, and one in the SD3.5 band says merging is already safe.
Pools whose pairs straddle the bands inherit the backbone family's verdict. On a FLUX-family backbone, routing stays on even for the low-cosine pairs, as the held-out pairs above show.
A pool cannot straddle families, since an adapter binds to the backbone it was trained on. Every pool therefore lives on one family and takes one verdict.
The family diagnostic has no learned component.

\subsection{Alignment by Pair Type}
\label{app:pairtype}
The broad-concept cohort gains less than the confirmation cohort, and the gate
predicts that difference from the adapters alone. We ran the delta-alignment
probe of Section~\ref{sec:autopsy} on $\AlignNn$ same-class pairs and
$\AlignNn$ cross-class pairs, drawn from the prompts the two cohorts actually
use. Same-class pairs are the more aligned, at $\AlignSameClass$ against
$\AlignCrossClass$, and the two sets do not overlap. The least aligned
same-class pair still exceeds the most aligned cross-class pair
($\AlignSameMin$ against $\AlignCrossMax$, $p{=}\AlignP$, Mann--Whitney).
The same-class set is drawn from both cohorts, so the contrast is class
relatedness rather than cohort membership.

\subsection{The Training-Length Axis}
\label{app:ladder}
Section~\ref{sec:ladder} varies one quantity: how long each adapter trains. This section records the protocol and the statistics (Table~\ref{tab:oor}, bottom).
The 500- and 1000-step pools are the stored intermediate checkpoints of the very training runs that produced the 1500-step adapters, recovered for all 30 concepts. No adapter is retrained and nothing else changes.
Each level reruns the full confirmation cohort (20 prompts $\times$ 10 seeds) under identical seeds and protocol with four arms: linear merging, LoRA Switch, \method{}: Random Split only and \method{} with the preview masks. The adapter-free base arm is shared across levels since that arm loads no adapter.
Paired per image, \method{} $-$ linear whole-image DINO is $+0.043$ ($t{=}7.2$, $n{=}200$) at the 500-step level, $+0.056$ ($t{=}7.8$, $n{=}200$) at 1000, and $+0.057$ ($t{=}7.4$, $n{=}200$) at 1500. The ordering \method{} with the preview masks $>$ Random Split only $>$ Switch $>$ linear holds at every level.

\begin{table}[!htbp]
  \caption{\textbf{Component ablation} on the screening prompts, as a paired change in Seg DINO against linear merging. Exclusive full-strength assignment is the active ingredient: the identical attention path routed \emph{soft and diluted} was null (Section~\ref{sec:autopsy}, a--f).}
  \label{tab:ablation}
  \centering
  \small
  \begin{tabular}{@{}lc@{}}
    \toprule
    Configuration & $\Delta$Seg DINO \\
    \midrule
    soft + diluted routing (Sec.~\ref{sec:autopsy}, a--f) & $\le +0.01$ (n.s.) \\
    exclusive, FFN layers only             & $+0.021$ \\
    exclusive, attention layers only       & $+0.088$ \\
    exclusive, deltas only after $t{>}0.5$ & $-0.011$ (n.s.) \\
    \textbf{full \method{} (all layers)}   & $\mathbf{+0.095}$ \\
    \bottomrule
  \end{tabular}
\end{table}

\begin{table}[!htbp]
  \caption{\textbf{Backbone generality} under the same protocol per backbone (``---'' = not run). ``Lift'' is the single adapter's paired Seg DINO gain over base on its own prompts (FLUX: the 30-subject, 10-seed $K{=}1$ cohort of Part~\ref{app:partB}); ``retention'' is the fraction of it that linear $1/K$ merging preserves at $K{=}2$, and the last column is the rate at which full-strength merging collapses. $^\dagger$whole-image DINO, \method{} $-$ merging, on the fresh-seed confirmation cohort. SD3.5's updates barely align; merging never breaks, so masking only shows its small cost (Sec.~\ref{app:strength_align}). Bottom: the probe's frozen defaults transfer by the mid-depth rule, and only a late block breaks it.}
  \label{tab:generality}
  \centering
  \small
  \begin{tabular}{@{}l@{\hspace{4pt}}c@{\hspace{4pt}}c@{\hspace{4pt}}c@{\hspace{4pt}}c@{\hspace{4pt}}c@{}}
    \toprule
    Backbone & null & lift & ret. & \method{} $\Delta$DINO & $w{=}1.0$ \\
    \midrule
    FLUX.1-dev & \checkmark & $\KoneLiftSeg$ & \KoneRetMain & $+0.057$$^\dagger$ & 67\% \\
    SD3.5-med & \checkmark & $+0.444$ & 73\% & $-0.034$$^\dagger$ & 0\% \\
    SD3.5-large & \checkmark & $+0.445$ & 83\% & $-0.040$$^\dagger$ & --- \\
    Qwen-Image   & \checkmark & $+0.404$ & 66\% & $+0.071$$^\dagger$ & --- \\
    \bottomrule
  \end{tabular}

  \vspace{3pt}
  \begin{tabular}{@{}lcc@{\hspace{10pt}}lcc@{}}
    \toprule
    \multicolumn{6}{@{}l}{\emph{Probe defaults re-validated on Qwen-Image ($n{=}100$/arm)}} \\
    block 15 & $+.013$ & n.s. & $\tau{=}0.5$ & $+.009$ & n.s. \\
    block 45 & $-.046$ & $t{=}-4.6$ & $\tau{=}0.7$ & $+.006$ & n.s. \\
    \bottomrule
  \end{tabular}
\end{table}

ImageReward tracks the same axis. Linear merging falls from $+0.40$ at the 500-step level to $+0.27$ at 1000 while \method{} holds at $+0.81$ and $+0.82$ ($n{=}200$ each). Preference therefore favors routing across the band where the public median sits.
The regional baseline degrades along the same axis. LoRAShop (matched) falls from $.168$ whole-image DINO at 500 steps to $.142$ at 1000 and $.119$ fully trained. Its official settings fall $.187$, $.167$, $.115$ ($n{=}200$ per level).
Table~\ref{tab:oor} (bottom, middle block) replays the headline comparison in that regime. Every ordering of Table~\ref{tab:main} holds at the public median's level.
The bottom block replays the comparison once more with adapters retrained under the community-default recipe (ai-toolkit's shipped FLUX settings). That recipe is the fallback LoRAShop's own paper leaves us, since LoRAShop trains on public community adapters and documents no recipe. These adapters land at the highest magnitude on the whole axis ($0.036$ against $0.030$ fully trained). Regional blending collapses hardest there (111/200 undetected), and \method{}'s margin grows to $+0.075$ ($t{=}9.1$).
Merging's damage needs no routed arm to see. At the 500-step level the merged pair scores $0.046$ whole-image DINO below the adapter-free base ($t{=}5.4$, paired). Composing two lightly trained adapters by merging is therefore worse than not composing at all. At 1000 merging only re-attains that base ($+0.011$, $t{=}1.2$).
The levels also serve as external coordinates for Sec.~\ref{app:prevalence}. In the survey's unit, layer-mean $\|\Delta W\|_F/\|W\|_F$ at shipped scale, the three levels measure $0.018$, $0.024$ and $0.030$ (medians over the 30 checkpoints). The 30 usable public subject adapters of that survey pin onto the axis as follows: 13 below the 500-step level, 5 between the 500- and 1000-step levels, 3 between 1000 and 1500, and 9 at or beyond the fully trained level.

\subsection{Native-Resolution Check}
\label{app:res}
The pathology and the repair are not artifacts of the $512^2$ operating point.
We rerun the entire confirmation cohort at FLUX's native $1024^2$ (all six arms, 20 prompts $\times$ 10 seeds, identical protocol; source: wholeimg\_conf1024, eval\_conf1024). The rerun preserves the ordering and every margin.
Whole-image DINO reads \method{} with the preview masks $.415$ $>$ Random Split only $.403$ $>$ linear $.382$ $\approx$ Composite $.381$ $>$ Switch $.370$ $>$ base $.294$.
Paired, \method{} $-$ linear $= +0.033$ ($t{=}5.0$, $n{=}200$), $-$ Switch $= +0.045$ ($t{=}6.7$), $-$ Composite $= +0.034$ ($t{=}5.1$).
Seg DINO reads \method{} $.455$ against linear $.402$, and ImageReward puts \method{} highest among composition methods ($.884$).
The probe's margin over the content-agnostic mode \emph{grows} at native resolution ($+0.013$, $t{=}3.1$, against $+0.006$ at $512^2$).
An earlier 3-seed spot check on the main benchmark agrees ($+0.049$ paired Seg DINO over merging, $p{=}8{\times}10^{-4}$; full-strength merging still collapses, 30\% segmentation failure). The operating-point dilemma is therefore resolution-independent.

\subsection{Which Mask Half Buys Which Failure}
\label{app:whylite}
Three arms close the mechanism behind the content-agnostic mode.
Their decision rules were fixed before measurement, and the protocol is the confirmation cohort's own: 20 prompts $\times$ 10 seeds, paired whole-image DINO, $n{=}200$ per comparison.

\paragraph{Identity does not read the partition's geometry.}
Sweeping the drawn partition from per-token random to $4\times4$ blocks to a vertical split leaves identity within a $0.008$ band (largest difference: block vs.\ random, $\DWlBlockFourVsRandom$, $t{=}\TWlBlockFourVsRandom$). Every arm in the sweep holds $\DWlBlockFourVsLin$ to $\DAblRandomVsLin$ over merging.

\paragraph{The text mask is the identity carrier.}
Cutting text routing \emph{inside} the content-agnostic arm, so that only the drawn image partition remains, forfeits $\DWlLiteTxtoffVsRandom$ ($t{=}\TWlLiteTxtoffVsRandom$) against the same arm with text routing intact.
That concession is larger than the routed arm's own $\DBindTxtoffVsFmoe$. What survives no longer separates from merging ($\DWlLiteTxtoffVsLin$, $t{=}\TWlLiteTxtoffVsLin$).
Token-to-concept exclusivity carries identity under every mask. The image-side mask cannot substitute for it.

\paragraph{The draw and the share are immaterial.}
On the main benchmark three independent draws of the Random Split score $.414$, $.409$ and $.407$ Seg DINO. Giving the first adapter a share of $.1$, $.3$, $.5$, $.7$ or $.9$ of the image tokens gives $.370$, $.391$, $.407$, $.417$ and $.408$: identity is flat for every share above $.1$, and only a near-empty share hurts.

\paragraph{Exclusivity is not a trajectory-level property.}
Re-drawing the Random Split at every denoising step changes identity by $\DWlRedrawVsRandom$ ($t{=}\TWlRedrawVsRandom$, n.s.). Holding one draw for the whole trajectory is therefore an implementation simplification, not a requirement.

\paragraph{Exclusivity is a token-level property, not a per-layer one.}
The geometry and trajectory results leave a sharper question, raised by the thinning reading of the partition. If avoiding double application were the whole mechanism, an independent random draw at \emph{every adapted layer} should work as well as one shared draw.
The per-layer draw does not.
We re-draw the partition per layer, deterministically keyed to the layer and otherwise identical to the shared-draw arm (same prompts, seeds, and settings; drop predicted before measurement). The per-layer draw keeps every single layer exclusive at native scale, so no update is ever applied twice anywhere. Only the ownership's persistence across depth is broken.
The arm loses $0.012$ whole-image DINO pooled ($t{=}-4.5$, $n{=}200$) and drops in every scenario (disjoint $-0.013$, overlapping $-0.012$, mixing $-0.010$; Seg DINO $-0.009$ pooled).
The arm still holds $+0.035$ over merging, so exclusive application as such carries most of the repair. A quarter of the partition's $+0.047$ gain over merging, however, requires the assignment to persist across depth.
A token must keep one owner through the network, not merely at each layer separately. The binding is a token-level assignment, and per-layer thinning cannot replace it.
The subject-swap control completes the pair. Deranging \emph{which} owner a token keeps costs $0.050$ (Sec.~\ref{app:controls}), and removing the owner's persistence costs $0.012$. Both the identity of the assignment and its persistence therefore carry load.
The same results answer why misassigned tokens do not scar their subject. The updates are low-rank biases on a shared computation, and the attention conversation mixes token representations at every block. A subject's appearance is therefore assembled across the canvas rather than pixel by pixel. The rendered outputs show no partition seams (Figs.~\ref{fig:qual}, \ref{fig:qual_full}, Part~\ref{app:partG}).
The assignment must preserve three properties: exclusivity, depth-persistence, and subject identity. These controls isolate exactly those three properties.

\paragraph{Exclusivity along the wrong axis does not repair.}
LoRA Switch is also exclusive, in time: at every step one adapter applies to all tokens at once.
If exclusivity as such were sufficient, running Switch at native scale should close its gap. Native scale instead widens the gap.
Raising Switch from its official $0.8$ to native scale on the confirmation cohort, everything else bit-identical, drops Switch from $0.352$ to $0.318$ whole-image DINO ($-0.034$, $t{=}{-}5.2$, $n{=}200$). That score sits below merging ($-0.030$, $t{=}{-}4.0$) and $-0.087$ below \method{} ($t{=}{-}9.8$).
The reading matches the per-layer redraw above. An assignment that hands every token to a different adapter every five steps breaks persistence along the trajectory, just as the redraw breaks persistence along depth. Full strength amplifies the thrash instead of the identity.
The exclusivity composition needs is spatial and persistent, not exclusivity per se.

\begin{figure*}[!tbp]
  \centering
  \includegraphics[width=.92\textwidth]{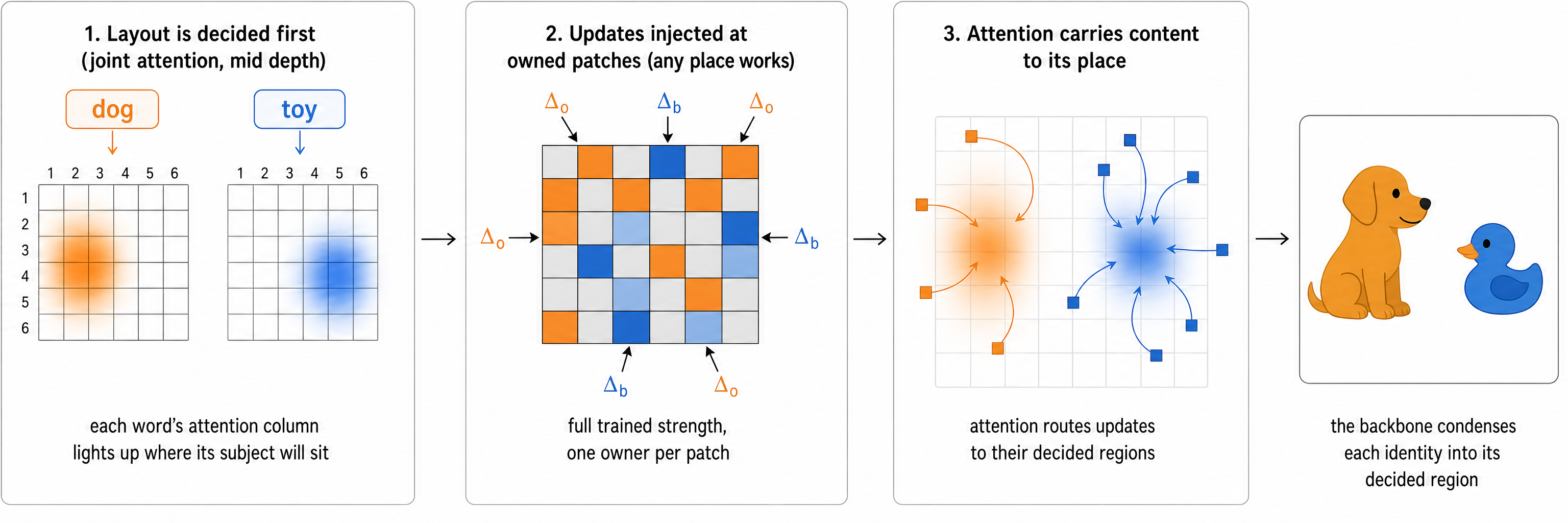}
  \caption{\textbf{The injection site need not be the output site.}
  Left: before the adapters matter, each word's attention column already lights up where its subject will sit (mid-depth joint attention).
  Middle: each adapter's update lands on its owned patches, full strength, one owner per patch.
  Right: the unmasked attention carries each injected identity into its decided region.}
  \label{fig:transport}
\end{figure*}

\paragraph{Placement is the other half's axis.}
Figure~\ref{fig:transport} illustrates the mechanism end to end: layout decided first, updates injected at owned patches, attention carrying each update's content to its decided region.
Table~\ref{tab:layout} scores placement directly.

\begin{table}[!tbp]
  \caption{\textbf{Placement, measured directly: on explicit left/right prompts the backbone's own layout prior carries every routing arm, and only the regional baseline collapses.} Spatial-relation satisfaction on the confirmation cohort's left/right prompts (CLIPSeg centroids, 10 prompts $\times$ 10 seeds per arm). All exclusive-routing variants and merging sit within noise of one another; identity, not placement, is where these arms separate (Sec.~\ref{app:whylite}). Distinct-class is the cleaner read: CLIPSeg cannot separate same-class instances (car\_A vs.\ car\_B), so those rows only test that two regions of the class exist. Undetected counts images where a prompted subject's region is empty; LoRAShop's 72 undetected subjects are its known segmentation collapse on fully trained adapters (Sec.~\ref{app:fairness}).}
  \label{tab:layout}
  \small
  \centering
  \begin{tabular}{@{}lcccc@{}}
    \toprule
    Mask / method & sat. & rate & distinct-cls. & undet. \\
    \midrule
    Linear ($1/K$ merge) & 69/100 & 0.69 & 0.85 & 6 \\
    LoRA Switch & 67/100 & 0.67 & 0.78 & 11 \\
    LoRAShop (matched) & 21/100 & 0.21 & 0.20 & 72 \\
    Random Split & 67/100 & 0.67 & 0.83 & 9 \\
    $4\times4$ block partition & 72/100 & 0.72 & 0.87 & 8 \\
    fixed vertical split & 70/100 & 0.70 & 0.80 & 7 \\
    random, per-step redraw & 72/100 & 0.72 & 0.87 & 8 \\
    \textbf{routed (\method{})} & 71/100 & 0.71 & 0.83 & 8 \\
    \bottomrule
  \end{tabular}
\end{table}

On explicit left/right prompts, every exclusive-routing variant and merging satisfy the stated relation at $0.67$--$0.72$. The backbone's own layout prior does that work, and only the regional baseline collapses.
The probe's layout earns its keep where no such prior resolves the contest, adding $\DAblWholeOvFmoeVsRandom$ over the drawn partition on overlapping prompts (Sec.~\ref{sec:ablations}).
The two halves of the binding therefore buy the two failure axes separately. Token exclusivity buys identity and closes the leakage channel. Spatial assignment buys placement where subjects share space.

\section{Scenario Boundaries}
\label{app:partD}
This part measures the two requests at the binding's boundary: attribute mixing and subject--style pairing.

\subsection{Attribute Mixing}
\label{app:mixing}
Attribute mixing requires two adapters to act on the same tokens, which token-level exclusive assignment forbids. We evaluate the scenario with the blinded GPT-4o rubric used elsewhere. The rubric scores $0$--$4$ for whether \emph{one} object realizes the requested shape of the first reference together with the color or material of the second.

On a cohort of eight deliberately high-contrast requests $\times$ 10 seeds, merging already fuses reasonably well ($1.68$), and no method separates from merging. Exclusive routing scores $1.68$. An attribute-factorized variant, exclusive in the joint space of tokens and network depth, scores $1.48$. Neither score differs significantly from merging's.
The factorized variant scores within noise of plain exclusive routing ($-0.20$, non-significant). The teaser's mixing panel (Figure~\ref{fig:teaser}) shows plain exclusive routing's own output.

Routing modifier tokens themselves changes nothing. This extension assigns each adjective exclusively to the identifier span it attends to most under the text encoder's self-attention (predictions fixed in advance). On the confirmation cohort the extension moves mixing by $+0.003$ ($t{=}0.3$, $n{=}50$) and leaves overlapping within noise. Disjoint prompts stay bit-identical because they contain no contested modifier.
The concept-to-attribute link carries no measurable load through the text side. The mixing boundary is a property of where the failure lives, not of how many token classes the router covers.

A segmentation-gated identity metric also mis-serves this scenario in both directions, rewarding two separately recognizable objects and penalizing a successful fusion. On the high-contrast cohort exclusive routing gains $\DMixHcFmoeVsLin$ Seg DINO over merging ($p{=}\PMixHcFmoeVsLin$), while the factorized variant scores $\DMixHcAsymVsLin$. We report both instruments.

\paragraph{Attribute binding under an external rubric.}
Identity metrics cannot say whether the requested attributes land on the requested object, so we score the binding directly. The score is BLIP-VQA yes-probability over questions derived mechanically from each prompt (``a vehicle with the texture of a car?''), the question form of T2I-CompBench's attribute scorer~\cite{huang2023t2icompbench}.
On the mixing cohort routing raises the binding score where merging does not move it. \method{} scores $.894$ against merging $.843$ and base $.838$: paired $+0.051$ ($t{=}2.9$, $n{=}50$) over merging and $+0.056$ ($t{=}3.6$) over base. Merging sits at the base's level ($+0.005$, n.s.).
Relation binding shows no cost anywhere. On overlapping prompts \method{} is at parity with merging ($+0.043$, n.s.). On the external non-spatial templates every arm is at parity ($+0.012$ pooled, n.s.).
The boundary refines. Exclusive assignment cannot give the fused object both subjects' identities. Exclusive assignment does, however, place the requested attributes on the requested object more reliably than merging.
The division of Sec.~\ref{sec:mixbound} is doing its work here. The updates stay exclusive, and the attention conversation blends the routed traits on the object.

\subsection{Subject $\times$ Style Composition}
\label{app:style}
Exclusive routing is a repair for interference between \emph{same-type} adapters. We therefore confirm that the pathology does not simply appear whenever two adapters co-reside.
On a subject $\times$ style cohort (15 prompts $\times$ 10 seeds), plain merging already preserves both factors. A far lighter intervention than exclusive routing, an asymmetric attention bias, leaves identity and style statistically unchanged ($+0.003$ Seg DINO, $p{=}0.75$; $+0.000$ style score, $p{=}0.99$). The bias also improves preference quality ($+0.113$ ImageReward, $p{=}8{\times}10^{-4}$).
These adapter types have no identity interference to repair. Our alignment gate predicts that boundary condition, which is the reason we scope the method to same-type subject adapters.

\section{Baseline Fairness and Reproduction}
\label{app:partE}
This part documents how each baseline ran, verifies the collapses are the regime's and not the harness's, and places our adapters among public releases.

\subsection{Baseline Fairness and Reproduction Notes}
\label{app:fairness}

\begin{table}[!htbp]
  \caption{\textbf{The whole training axis in one table: regional blending trails routing at every level and collapses at convergence, while routing holds throughout.} The regional baseline's healthy anchors are its released demos and the third-party cohort (Sec.~\ref{app:fairness}). Top: 28-prompt benchmark on fully trained adapters ($n{=}280$/arm). Bottom: the confirmation cohort at three training levels and under the community-default recipe ($n{=}200$/arm, protocol of Table~\ref{tab:main}); the 1000-step level is the public-median regime and carries the full baseline set; fail counts images where CLIPSeg finds no region for a prompted concept. The official-HP rows run the released 1024$^2$/30-step settings end to end. Best identity value (DINO / Seg DINO) in each block bold, second best underlined.}
  \label{tab:oor}
  \centering
  \small
  \begin{tabular}{@{}lcccc@{}}
    \toprule
    \multicolumn{5}{@{}l}{\emph{28-prompt benchmark, fully trained adapters}} \\
    Method & Seg DINO & Seg CLIP & CLIP-T & IR \\
    \midrule
    LoRAShop & .121 & .611 & .214 & $-1.59$ \\
    SSR-Merge$^{\P}$ & --- & --- & .162 & $-2.25$ \\
    \bottomrule
  \end{tabular}

  \vspace{3pt}
  \begin{tabular}{@{}lccc@{}}
    \toprule
    Method & DINO & Seg D. & fail \\
    \midrule
    \multicolumn{4}{@{}l}{\emph{500-step level}} \\
    Linear $1/K$ merge & \underline{.241} & \underline{.270} & 7/200 \\
    \textbf{\method{}: preview masks always} & \textbf{.284} & \textbf{.326} & 1/200 \\
    LoRAShop (matched) & .168 & .075 & 36/200 \\
    LoRAShop (official) & .187 & .112 & 36/200 \\
    \midrule
    \multicolumn{4}{@{}l}{\emph{1000-step level, the public median}} \\
    Linear $1/K$ merge & .299 & .324 & 9/200 \\
    LoRA Switch & .309 & .346 & 3/200 \\
    \method{} (Random Split only) & \underline{.342} & \underline{.374} & 2/200 \\
    \textbf{\method{}: preview masks always} & \textbf{.355} & \textbf{.387} & 2/200 \\
    LoRAShop (matched) & .142 & .072 & 70/200 \\
    LoRAShop (official) & .167 & .107 & 58/200 \\
    \midrule
    \multicolumn{4}{@{}l}{\emph{fully trained}} \\
    Linear $1/K$ merge & \underline{.348} & \underline{.368} & 0/200 \\
    \textbf{\method{}: preview masks always} & \textbf{.405} & \textbf{.452} & 2/200 \\
    LoRAShop (matched) & .119 & .047 & 99/200 \\
    LoRAShop (official) & .115 & .081 & 122/200 \\
    \midrule
    \multicolumn{4}{@{}l}{\emph{community-default recipe (their regime, our prompts)}} \\
    Linear $1/K$ merge & .331 & .353 & 7/200 \\
    \method{}: Random Split only & \underline{.387} & \underline{.425} & 2/200 \\
    \textbf{\method{}: full} & \textbf{.406} & \textbf{.444} & 1/200 \\
    LoRAShop (matched) & .116 & .058 & 111/200 \\
    LoRAShop (official) & .125 & .096 & 101/200 \\
    \bottomrule
    \multicolumn{4}{@{}l}{\small $^{\P}$99\% segmentation failure; identity metrics undefined.}
  \end{tabular}
\end{table}

All baselines run on the identical testbed (30 adapters, 28-prompt main benchmark, seeds 100--109, same evaluation stack).
Method-specific hyperparameters follow each official release, with no per-backbone re-tuning attempted for any baseline. \method{} receives the same treatment, its defaults frozen once on the main benchmark. \textbf{LoRA Switch} uses switch interval $5$ and lora\_scale $0.8$ (official). Its backbone-tied settings (28 steps, guidance 3.5, $512^2$) come from the testbed, since the official SD settings (200 steps, CFG 10) do not transfer to Flux.
\textbf{LoRA Composite} uses uniform per-adapter averaging at lora\_scale $0.8$ (official). Under Flux's distilled guidance the official per-adapter-CFG average reduces to per-adapter velocity averaging.
\textbf{LoRAShop} uses the official pipeline and settings ($1024^2$, 30 steps, guidance 3.5, max sequence 256, \texttt{lora\_rank} 16).
There are three reproduction notes. (i) We pin \texttt{transformers} to a version compatible with the release's \texttt{diffusers} 0.31. (ii) The release's CLI default \texttt{edit\_start\_step}$=0$ produced degenerate output on all adapters we tried. The pipeline signature's default of $8$ matches the paper's design (mask extraction precedes blending). We use $8$. (iii) Adapters trained with $\alpha \neq r$ load at their native scaling (a one-line compatibility fix, verified bit-identical on $\alpha{=}r$-style behavior).
Per-prompt pipeline rebuilds (an engineering workaround for adapter cycling) add ${\sim}12$s/image to its cost figure and do not affect outputs.
With its released demo adapters and example settings LoRAShop reproduces cleanly (Section~\ref{sec:main}). On the sixteen third-party adapters LoRAShop runs healthily (Sec.~\ref{app:ext20}).
On our pool the degradation tracks the training axis inside the identical harness. At the 500-step level LoRAShop already trails routing, with 36 of 200 subjects undetected, and at full training 99 of 200 (Table~\ref{tab:oor}).
The setup is not the cause; the adapters' training is.
We also adapted LoRAShop toward the high-magnitude regime, lowering the LoRA scale during its mask-extraction phase only ($w{=}0.5$ and $0.3$, generation phase untouched, pre-registered design).
The two weights yield outputs bit-identical to each other, since the extraction pipeline max-normalizes and thresholds its maps and so absorbs the scale.
The masks do change against the unadapted run, but the score does not: $.119$ whole-image DINO versus $.119$, with 105 of 200 subjects undetected versus 99.
The community-default-recipe block of Table~\ref{tab:oor} closes the remaining reading. Adapters trained by the ecosystem's own shipped settings sit at even higher magnitude and collapse harder still (111/200). The regime is therefore the community default's, not our testbed's.
The collapse is not a mask-extraction-weight artifact.
\textbf{SSR-Merge} uses official code and stack end-to-end (default regularization, calibration prompt = each adapter's trigger phrase, merged artifact applied at its emitted native scale).
The released cat/dog demo reproduces cleanly (a clean two-subject render), confirming implementation and environment.
With our fully trained adapters the merged artifact collapses at every scale ($\alpha{=}1.0/0.5/0.25$). We cross-checked by converting the merged LoRA bit-identically into the unified testbed's format (per-projection split of the fused layers, round-trip delta error $0$). We observed the identical collapse there, which excludes application-side artifacts.
One observation we isolated may be independently useful. Flux DreamBooth adapters trained to convergence have \emph{co-adapted} dual-block and single-block components. Applying the single-block LoRA alone collapses generation in two independent frameworks even though the full adapter is healthy. Merge-time calibration is therefore sensitive to how adapter components are applied. Disentangling this interaction is future work.
The release pins the environment and records every baseline's settings, seeds and commits; per-image outputs and merged artifacts are available on request, so each reported collapse can be rerun and inspected.

\subsubsection{Mask-Source $\times$ Operator-Level Crossover}
\label{app:xover}
\begin{figure*}[!tbp]
  \centering
  \includegraphics[width=.9\textwidth]{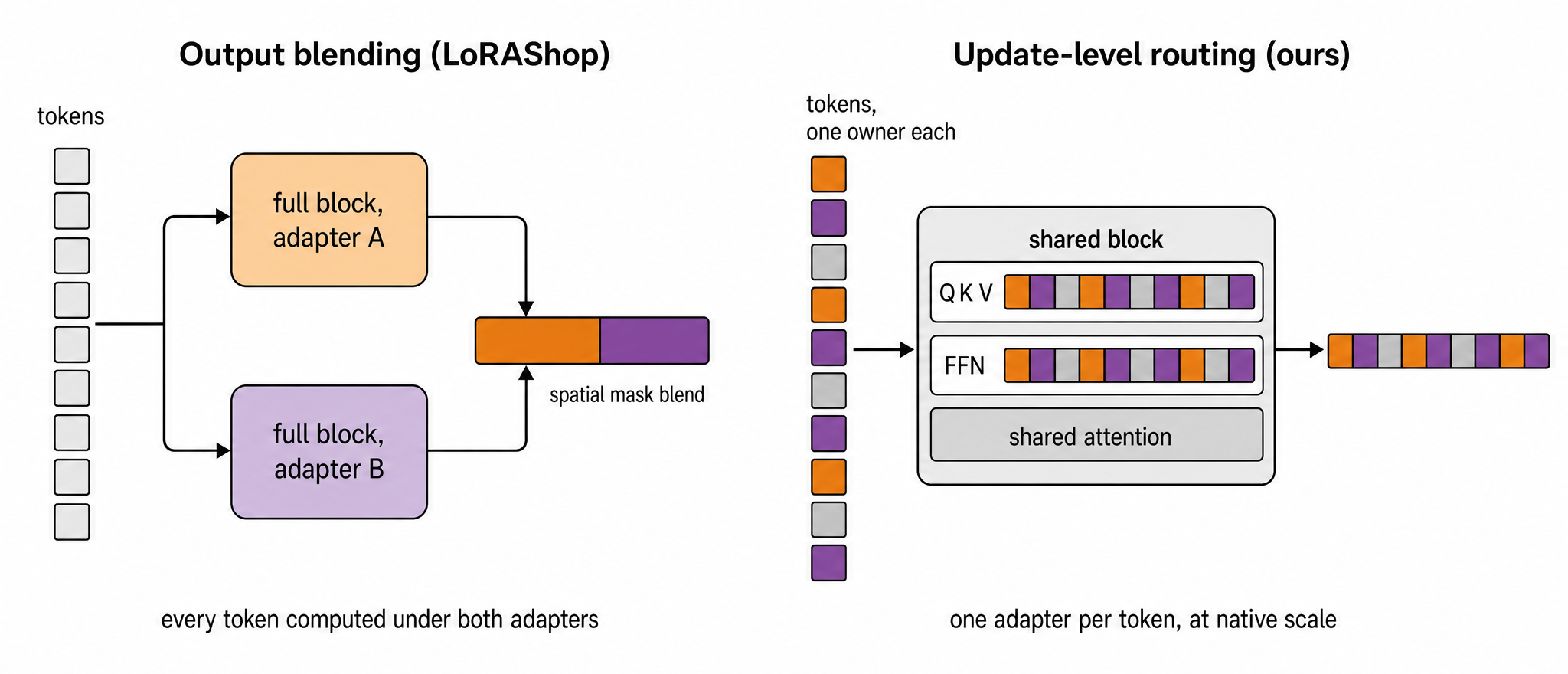}
  \caption{\textbf{Where exclusivity sits decides whether the binding completes.}
  Output blending (left) computes every token under every adapter and blends the block outputs under spatial masks, so no token receives a single-adapter computation.
  Update-level routing (right) gives each token one owner inside every adapted layer, the shared attention untouched, so the single-adapter equivalence and pool invariance hold.}
  \label{fig:levels}
\end{figure*}
The update-level placement, not the mask source, carries the gain (Figure~\ref{fig:levels}).
We fill the two off-diagonal cells between \method{} and LoRAShop on the identical testbed (21 spatial prompts, seeds 100--109, matched $512^2$ configuration). Each pipeline's masks are exported bit-identically per prompt--seed pair. We drive LoRAShop's attention-prior masks through our exclusive update-level rule, and conversely our routed winner-take-all masks replace LoRAShop's inside its output blending.
Under our operator, LoRAShop's masks match the full method ($\DXoverAVsFmoe$ whole-image DINO, $p{=}\PXoverAVsFmoe$, $n{=}\NnXoverAVsFmoe$) and gain $\DXoverAVsLs$ over LoRAShop itself.
Under LoRAShop's blending, our masks stay at its level ($\DXoverBVsLs$).
The two mask families are nearly interchangeable. Where the routing acts decides the outcome, the same conclusion the content-agnostic mode reaches from the opposite direction (Section~\ref{sec:ablations}).

\subsubsection{Trigger-Phrase Stress Tests}
\label{app:trig}
Span matching anchors on the trigger token, so three prompt families probe its failure modes (6 prompts $\times$ 10 fresh seeds each, paired Seg DINO, \method{} $-$ linear). Class nouns replaced by synonyms (car $\to$ automobile, cup $\to$ mug, purse $\to$ handbag) give $+0.074$ ($t{=}4.6$, $n{=}60$). One subject named by class only, with the trigger omitted, gives $+0.066$ ($t{=}2.9$, $n{=}56$). The same trigger repeated twice in one prompt gives $+0.089$ ($t{=}3.3$, $n{=}56$).
No prompt crashes the router and no condition degrades below merging. The class-word synonym shifts the span by at most the class token. An unnamed subject's adapter simply never activates, and a repeated trigger collapses to a single named adapter.
A constructed worst case then tests the collision claim directly: two adapters sharing a verbatim-identical designation, and one designation nested inside another as a substring. Both cases compose at parity with the unique-trigger control ($+0.005$ and $+0.023$ whole-image DINO, $n{=}50$ paired, both n.s., zero segmentation failures). Each occurrence binds to its own adapter in prompt order.

\paragraph{False activation on natural prompts.}
Pool invariance is only as good as the identifiers, so we measure how often identifiers fire on prompts that never meant to call them.
Over $73{,}718$ real user prompts from a public prompt corpus, no prompt matches any of our thirty shipped identifiers (trigger with class word). The measured false-activation count is $0$.
We match the 87 surveyed public cards on their documented keys alone, an upper bound since the router additionally requires the class word. Cards that document a dedicated unique token fire on $0.007\%$ of prompts on average (max $0.065\%$). Cards that invoke a plain name fire on $0.107\%$ (max $0.465\%$, the most-prompted celebrity in the corpus, where a mention is plausibly an intended invocation).
The unique-designation contract keeps the pool-invariance guarantee meaningful on a loaded shelf. The audit above shows most releases can meet the contract.
Across the surveyed shelf's $3{,}741$ pairs, between $38\%$ and $84\%$ meet the premise as released. The span is set by whether ambiguous style cards document an invocation. Verbatim collisions are $0.9\%$, and colliding designations still resolve positionally.

How often do real releases collide at all?
We audited trigger documentation across the magnitude survey's random sample (Sec.~\ref{app:prevalence}), 87 cards, 33 subject and 54 style.
All 33 subject cards are classifiable.
Twelve document a dedicated rare token, seventeen invoke a plain name, one uses only common words, and three document no invocation phrase.
Verbatim collisions touch 5 of 528 subject pairs ($0.9\%$).
Three are duplicate Emma Watson releases pairing on the shared name. One is a duplicate Jenna Ortega pair, and one is a reuse of the community convention token \texttt{ohwx}.
$81.4\%$ of subject pairs compose as-is, and $82.4\%$ document an invocation on both sides, which is all the designation ledger needs.
Every colliding pair is in that recoverable set.
Span routing binds each occurrence to its own adapter by position, whereas a merged weight sum cannot separate identical triggers at all.
Pooling the 61 fully classified cards of both strata gives the same rates ($77.9\%$ as-is, $78.2\%$ documented). The remaining 26 style cards truncate before any trigger section in the archived snippets, so we exclude them rather than guess.
An adapter that documents no unique designation sits outside the router's contract. Such an adapter can still ride the merged fallback or take a user-assigned alias in the ledger. Either path leaves the pool-invariance guarantee intact for the named rest.

\subsubsection{External 16-Adapter Cohort}
\label{app:ext20}
Candidates come from the magnitude survey's random Hugging Face sample (Sec.~\ref{app:prevalence}): 24 publicly released FLUX subject adapters from independent creators, ranks 1--64, in both common weight formats.
A behavioral gate declared before measurement admits an adapter whose $K{=}1$ identity lift over the base clears the anchor threshold under the identical protocol; 16 of 24 pass. References are the adapters' own $K{=}1$ renders, exactly the protocol of the four-adapter cohort above.
We compose 18 held-out two-subject pairs (10 seeds each, $n{=}180$ per arm, whole-image DINO since person-class subjects defeat the segmenter). \method{} $-$ merging $= \DExtBFmoeVsLin$ ($p{=}\PExtBFmoeVsLin$); LoRAShop (matched) $-$ merging $= \DExtBLsmVsLin$ ($p{=}\PExtBLsmVsLin$); LoRAShop $-$ \method{} $= \DExtBLsmVsFmoe$ ($p{=}\PExtBLsmVsFmoe$). SSR-Merge collapses ($\DExtBSsrVsFmoe$ against \method{}).
On adapters no one in this paper trained, with baselines running healthily, exclusive routing still carries the margin. Adapter identities are listed in the code release as repository ids.

\subsection{Where Our Adapters Sit Among Public Releases}
\label{app:prevalence}
We measured the update magnitude of the most-downloaded publicly released
FLUX.1-dev LoRAs on the Hugging Face Hub. The unit is the layer-mean
$\|\Delta W\|_F / \|W\|_F$ at each adapter's shipped scale. The sample is 85
usable adapters after pre-registered exclusions of NSFW, collection, utility
and duplicate releases (30 subject, 55 style, selection ledger in the
released records).
Two findings matter for the claims of this paper.
First, the public shelf sits on the same training axis as our measurements.
Our fully trained set has mean magnitude $0.030$. The public median is
$0.012$--$0.022$ per stratum, and the p75 is $0.031$--$0.044$.
In the same unit, our 500-, 1000- and 1500-step checkpoints measure $0.018$,
$0.024$ and $0.030$ (medians over the 30 concepts; the 1500-step level is the
fully trained set itself). The public subject median falls between the 500-
and 1000-step levels, and the p75 reaches the fully trained level
(per-adapter pinning: Sec.~\ref{app:ladder}).
$84\%$ of the public sample exceeds the weakest cohort we anchor the
collapse to.
Second, magnitude alone does not determine the outcome. The ComposLoRA
community adapters carry magnitudes comparable to ours ($0.032$ mean) yet
merge safely, because their updates are near-orthogonal
(Sec.~\ref{app:extcohort}). No magnitude boundary separates the
collapsing compositions from the surviving ones.
That absence restates the directional account. How much is injected does not
decide the pathology; where the updates point does.

\section{External Validation and Generality}
\label{app:partF}
This part tests the repair beyond the testbed: an external benchmark, training-time methods, community adapters, a second subject suite, and the high-$K$ ceiling. Table~\ref{tab:settings} gathers the evaluation settings of the paper in one place.
\begin{table*}[!tbp]
  \caption{\textbf{Every evaluation setting of the paper}, with \method{} $-$ linear merging in that setting's primary identity metric (GPT-4o rubric axes for ComposLoRA).}
  \label{tab:settings}
  \centering\small
  \begin{tabular}{@{}llr@{}}
    \toprule
    Setting & What varies & \method{} $-$ merging \\
    \midrule
    Main benchmark (Table~\ref{tab:main}) & three scenarios, 30 subjects & $+0.068$ Seg DINO \\
    Held-out confirmation (Table~\ref{tab:main}) & unseen prompts and seeds & $+0.057$ DINO \\
    Broad cohort (Sec.~\ref{app:pairtype}) & the 21 adapters the suite leaves unseen & $\DBroadFmoeVsLin$ Seg DINO \\
    External templates (Sec.~\ref{app:extprompts}) & externally authored phrasing & $\DExtTplWhole$ DINO \\
    Sixteen third-party adapters (Table~\ref{tab:ext20}) & adapters trained by others & $+0.034$ DINO \\
    Qwen-Image / SD3.5 (Table~\ref{tab:generality}) & backbone & $+0.071$ / $-0.034$ DINO \\
    ComposLoRA (Table~\ref{tab:ext20}) & benchmark, U-Net backbone & $+0.048$ comp., $+0.205$ image \\
    CustomConcept101 (Sec.~\ref{app:cc101}) & second subject suite, 101 pairs & $+0.047$ DINO \\
    \bottomrule
  \end{tabular}
\end{table*}

\subsection{External Benchmark (ComposLoRA)}
\label{app:composlora}
We port \method{} to the ComposLoRA testbed~\cite{zhong2024multi} without retuning.
Its adapters target SD1.5/SDXL U-Nets, whose cross-attention is exactly the image-to-text quadrant our probe reads, so the two-pass recipe transfers directly. An eight-step pass~1 records cross-attention under the benchmark's official merged operating point. Pass~2 routes each adapter exclusively at full strength.
We follow the official protocol (512$^2$, 200 DPM++ steps, guidance 10, seed 111, all two-adapter compositions containing at least one character). We score with the benchmark's own comparative GPT-4o rubric, running both image orders per pair to cancel position bias (gpt-4o replaces the retired gpt-4-vision-preview, temperature 0).
Across $210$ ordered pairs, \method{} scores at or above every baseline on both of the benchmark's $0$--$10$ axes.
On composition quality the routed arm gains $+0.048$ against merging (34 wins, 28 losses, 11 ties over 73 pairs), $+0.123$ against Switch (26/18/17 over 61) and $+0.066$ against Composite (30/20/26 over 76). On image quality the gains are $+0.205$, $+0.033$ and $+0.046$ respectively.
No comparison favors a baseline. The image-quality gain over merging is individually significant ($p{=}0.016$, paired), and the composition-quality margins read as parity.
The alignment gate predicts exactly this outcome. A delta-alignment probe on these community adapters gives mean cosine $0.00$--$0.05$. That range places the benchmark in the near-orthogonal regime in which merging is expected to survive, so exclusive routing finds no interference to remove.
The result to take from this benchmark is therefore transfer without regression, on adapters, a backbone family and prompts the method never saw.

\subsection{Training-Time Methods on the SD1.5 Benchmark}
\label{app:tg}
Training-time composition methods supply the upper-bound reference for the SD1.5 setting (per-method statistics: Table~\ref{tab:tg}). SD1.5 is where these methods run. MoLE's gate training requires per-concept instance images, and its official stack targets SD1.5, as does MultiBooth's regional module.

\begin{table}[!tbp]
  \caption{\textbf{Training- and test-time anchors on the SD1.5 benchmark} (merging .321), methods that retrain or optimize per image, under their official recipes on the shared stage (Sec.~\ref{app:tg}). Best DINO bold, second underlined.}
  \label{tab:tg}
  \centering
  \small
  \begin{tabular}{@{}lccc@{}}
    \toprule
    Method & DINO$\uparrow$ & \multicolumn{2}{c}{$\Delta$ vs.\ merging} \\
    \midrule
    MoLE (per-prompt gates) & .293 & $-.028$ & \\
    MultiBooth (regional) & .325 & $+.005$ & \\
    TARA (retrains every adapter) & \underline{.349} & $+.028$ & \\
    Mix-of-Show (retrains + layouts) & \textbf{.493} & $+.172$ & \\
    CLoRA (test-time optimization) & .316 & $-.005$ & \\
    \method{} port (training-free) & .300 & $-.021$ & \\
    \bottomrule
  \end{tabular}
\end{table}

The protocol, declared before measurement, fixes one bench for all arms: SD1.5 at $512^2$, 30 subject adapters, 15 held-out two-subject prompts (10 disjoint, 5 overlapping), 5 samples per prompt at a fixed seed. Every arm is scored with the whole-image DINO protocol of the external cohort.
MoLE trains its gates per prompt under the official recipe (400 steps, lr $10^{-5}$). MultiBooth runs its official regional module with per-prompt layouts. TARA~\cite{peng2026tara} retrains one module per subject with its official script and composes them with its official token-masked inference (1000 steps per module, single-token identifiers as its protocol requires, one alias per subject recorded with the code). The \method{} port applies the routing rule of Sec.~\ref{app:composlora} without any training. CLoRA~\cite{meral2025clora} runs its official test-time attention optimization on the unchanged adapters. Mix-of-Show~\cite{gu2024mixofshow} retrains one ED-LoRA per subject, fuses them with its official gradient fusion, and samples with its official regional control, whose layout boxes are user input, recorded with the code.
Paired per image ($n{=}75$ per arm), MoLE lands $.028$ whole-image DINO below merging ($t{=}-2.70$, $p{=}.009$) and below the training-free port. MultiBooth composes at merging's level ($+.005$, $t{=}0.39$) while giving up $-.033$ CLIP-T ($t{=}-7.49$, $p{=}10^{-10}$). The port costs $-.021$ ($t{=}-2.28$), the same small toll the SD3.5 family pays in Sec.~\ref{sec:generality}.
TARA clears merging without layouts ($+.028$, $t{=}2.41$, $p{=}.019$; Seg DINO $.347$ vs merging's $.306$), paying $-.023$ CLIP-T and a retraining requirement. Mix-of-Show, which retrains and takes user layout boxes, sets the group's ceiling ($.493$ whole-image DINO, $+.172$ over merging, $t{=}13.9$). Mix-of-Show also pays the most prompt fidelity of any arm (CLIP-T $.215$, $-.047$ under merging). CLoRA's per-image optimization composes at merging's level ($-.005$, $t{=}-0.41$) at $59.6$\,s per image. Inference-time attention optimization therefore buys no identity.
The reading is scoped by construction. The ceilings in this group are bought with retraining (TARA) or retraining plus user layouts (Mix-of-Show), and neither has an MMDiT instantiation. On the regime this paper addresses, for adapters that ship as weights, update-level routing remains the entry that composes without training, per-image optimization, or layouts.

\subsection{The Four-Adapter External Cohort}
\label{app:extcohort}
The cohort loads four subject adapters trained and released by other groups,
unchanged. \texttt{ext\_cat} and \texttt{ext\_dog} are the demonstration
LoRAs shipped with SSR-Merge. \texttt{harry} and \texttt{daiyu} are publicly
released character LoRAs from FreeFuse~\cite{liu2026freefuse}, which was unreviewed when this paper was submitted and has since appeared in TMLR; its adapters serve here as third-party test artifacts, and the comparison against the method itself follows at the end of this section. All four are FLUX.1-dev adapters, so the backbone,
sampler and resolution match the rest of this paper at 28 steps, guidance
$3.5$ and $512{\times}512$. The reference-free divergence probe measures the DINO distance between base
and adapter outputs at $K{=}1$ under the same seed. The four adapters score $\DivExt$, against $\DivStrong$ for our
own fully trained set and $\DivDemo$ for the demo adapters of a released composition
method, measured under the identical protocol. The cohort is 16 prompts covering the
disjoint and overlapping scenarios, ten seeds each (700--709), seed-paired
across arms. Attribute mixing is excluded because two of the four concepts are
people, for whom attribute transfer is not a composition we wish to report.
Trigger phrases are the ones each release documents (\texttt{sks} for the two
animals, \texttt{harry potter} and \texttt{daiyu\_lin} for the characters).
This cohort is not scored with CLIPSeg, because stylized character
renders fall outside its reliable range. The whole-image metric, which
excludes no image, is the primary and only identity score here.
The two character adapters are used solely as off-the-shelf test artifacts
for measuring composition on adapters we did not train.
We generate no assets beyond this evaluation and release prompts and scores
only, not the adapters or their outputs.

\paragraph{FreeFuse.}
FreeFuse routes at the update level too, but only on the image side: it masks the image tokens per adapter and sums the adapters on every text token outside the trigger spans, so the text-side collision of Sec.~\ref{sec:autopsy} remains. We ran its released code at its own settings with our adapters, prompts and seeds on the main benchmark at $1024^2$ over 20 seeds (Table~\ref{tab:freefuse}). Replacing \method{}'s text rule with FreeFuse's lowers Seg DINO from $.428$ to $.367$, more than the whole margin between the two methods; the Random Split alone reaches $.422$ with no layout mask, and the gate adds the remainder.
\begin{table}[!htbp]
  \caption{\textbf{FreeFuse under its released code.} Seg DINO on the main benchmark at $1024^2$, 20 seeds, same adapters, prompts and seeds for every row.}
  \label{tab:freefuse}
  \centering\small
  \begin{tabular}{@{}lc@{}}
    \toprule
    Method & Seg DINO$\uparrow$ \\
    \midrule
    FreeFuse & .374 \\
    FreeFuse, attention bias off & .359 \\
    \method{}: full with FreeFuse's text rule & .367 \\
    \method{}: Random Split only & .422 \\
    \textbf{\method{}: full} & \textbf{.428} \\
    \bottomrule
  \end{tabular}
\end{table}

\subsection{CustomConcept101}
\label{app:cc101}
A second subject suite tests whether the margin depends on our 30 subjects. We train one adapter per CustomConcept101 subject~\cite{kumari2023multi} with the paper's recipe unchanged and compose all 101 of the benchmark's subject pairs under its 12 prompt templates, two seeds each, 2,424 images per arm, with no selection; the design was fixed before generation. Arms are the adapter-free base, linear merging, the Random Split only and \method{}.
\begin{center}\small
\begin{tabular}{@{}lcc@{}}
\toprule
 & DINO$\uparrow$ & Seg DINO$\uparrow$ \\
\midrule
Base, no LoRA & .163 & .199 \\
Linear ($1/K$) & .213 & .239 \\
\method{}: Random Split only & .231 & .279 \\
\textbf{\method{}: full} & \textbf{.259} & \textbf{.316} \\
\bottomrule
\end{tabular}
\end{center}
Paired per image, \method{} $-$ merging is $+.047$ whole-image DINO ($n{=}2{,}424$, win rate $76\%$) and the Random Split alone $+.018$; CLIP-T is flat across arms ($.257$--$.261$). The ordering of Table~\ref{tab:main} holds on a suite the method never saw.

\subsection{Concept Coverage at High $K$}
\label{app:kceiling}
We tested whether the parity with the base model at $K{\ge}4$ comes from
routing or from the backbone. We fixed the test before running it. For every
image we count how many of the $K$ prompted subjects the detector locates,
using the same detector and threshold as the identity metric. Nothing is
regenerated.

\begin{center}\small
\begin{tabular}{@{}lccc@{}}
\toprule
Subjects located & $K{=}3$ & $K{=}4$ & $K{=}5$ \\
\midrule
Base (no LoRA)   & \CovBaseKThree & \CovBaseKFour & \CovBaseKFive \\
Linear ($1/K$)   & \CovLinKThree  & \CovLinKFour  & \CovLinKFive \\
\method{}        & \CovFmoeKThree & \CovFmoeKFour & \CovFmoeKFive \\
\bottomrule
\end{tabular}
\end{center}

The base model never draws all $K$ subjects, so a layout ceiling exists, and
the ceiling is the backbone's. Merging sits below the base model at every
count, and \method{} is above it at $K{=}5$.
The test's second half leaves the parity in place. Restricted to images where all
$K$ subjects are present in both arms, the margin over the base model is
$+0.048$ at $K{=}3$ but null at $K{=}4$ and $K{=}5$. Those subsets are small,
at 18 and 14 images, so we do not read the null as evidence of no effect.
The parity stands as our limit.

The margin over the baselines nonetheless persists: at $K{=}4$, $6$ and $8$ (20 seeds) every arm declines as each owner's share of the tokens falls as $1/K$, and \method{} stays above both.

\begin{center}\small
\begin{tabular}{@{}lccc@{}}
\toprule
Seg DINO, 20 seeds & $K{=}4$ & $K{=}6$ & $K{=}8$ \\
\midrule
\method{} & .310 & .233 & .164 \\
Linear ($1/K$) & .233 & .195 & .144 \\
LoRA Switch & .260 & .205 & .149 \\
\midrule
\method{} $-$ linear & $+.077$ & $+.038$ & $+.020$ \\
\bottomrule
\end{tabular}
\end{center}

The claim of the paper is therefore scoped to $K{\le}8$: from $K{=}4$ on no method we test exceeds the adapter-free base on identity, and the ordering among methods is what survives.

\section{Supplementary Figures}
\label{app:partG}
\begin{figure}[!tbp]
  \centering
  \includegraphics[width=.60\linewidth]{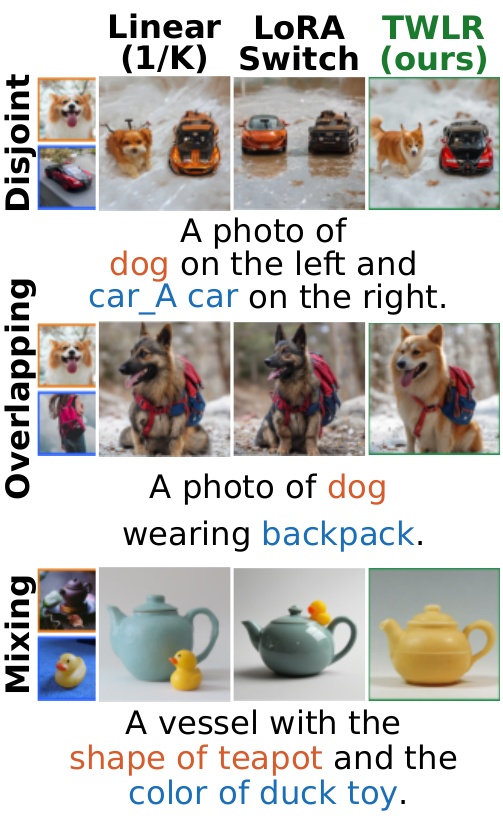}
  \caption{\textbf{Each scenario fails in its own way, and \method{} repairs both
  ways.} One scenario per row, one shared seed on the spatial rows.
  Disjoint and overlapping fail by identity loss: merging shrinks the dog and
  swaps the corgi, Switch drops the dog. Mixing fails by attribute leakage:
  only \method{} fuses one duck-colored teapot (all methods: Figure~\ref{fig:qual_full}).}
  \label{fig:qual}
\end{figure}

\begin{figure*}[!tbp]
  \centering
  \includegraphics[width=\linewidth]{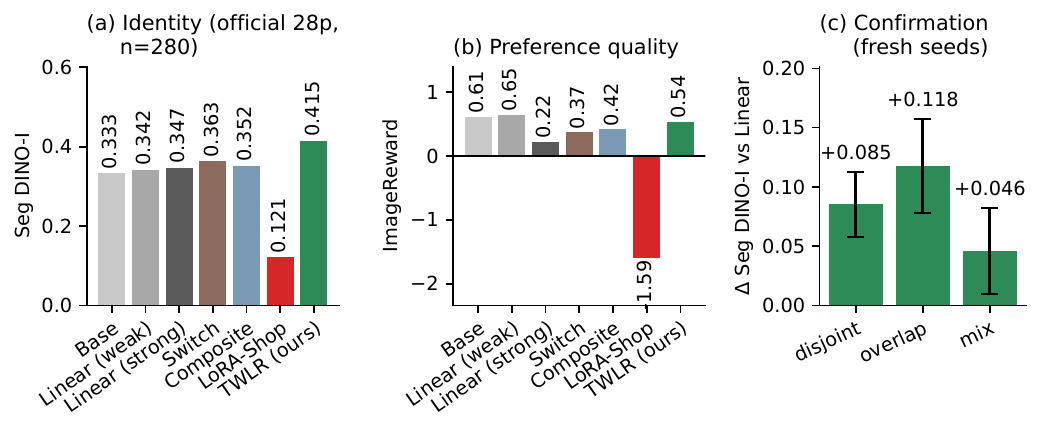}
  \caption{\textbf{Main quantitative results.} (a,b)~Main benchmark (composition methods on fully trained adapters vs.\ base; \method{} bars are the preview masks always configuration), where \method{} raises identity above base while restoring preference quality to base level. (c)~Fresh-seed confirmation deltas by scenario (bars are paired means, whiskers are 95\% CI).}
  \label{fig:main}
\end{figure*}

\begin{figure*}[!tbp]
  \centering
  \includegraphics[width=\linewidth]{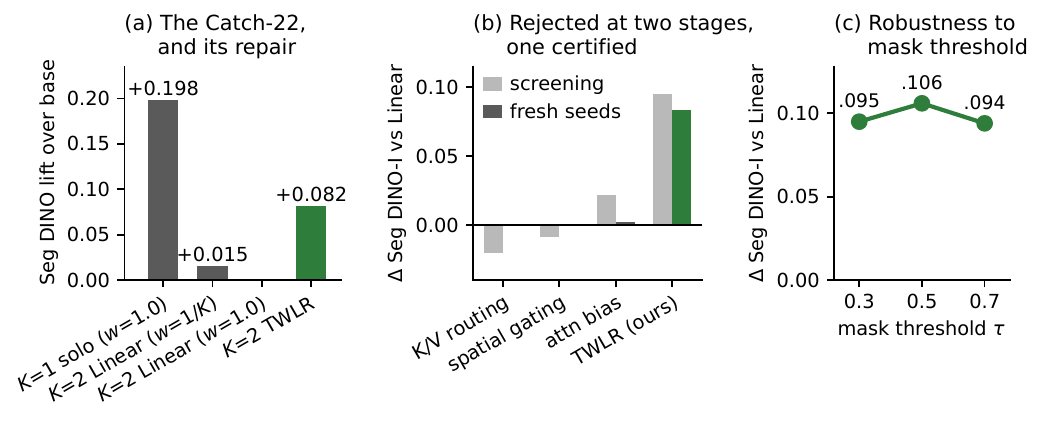}
  \caption{\textbf{Analysis.} (a)~The Catch-22, where the $K{=}1$ identity lift ($\KoneLiftSeg$) evaporates under $1/K$ merging and collapses at $w{=}1.0$, the zero bar, where 67\% of images lose their segmentable subject; \method{} recovers the lift at full strength. (b)~Our own method candidates die at two stages: K/V routing and spatial gating never go positive at screening; the attention-logit bias clears screening ($\DBiasScreen$, $p{=}\PBiasScreen$) yet keeps only $\DBiasConfirm$ on confirmation, an $89\%$ decay; \method{} alone survives, keeping $88\%$. (c)~Threshold robustness. Figure~\ref{fig:qual_full} completes the gallery with every method's grid.}
  \label{fig:story}
\end{figure*}

\begin{figure*}[!tbp]
  \centering
  \includegraphics[width=.80\linewidth]{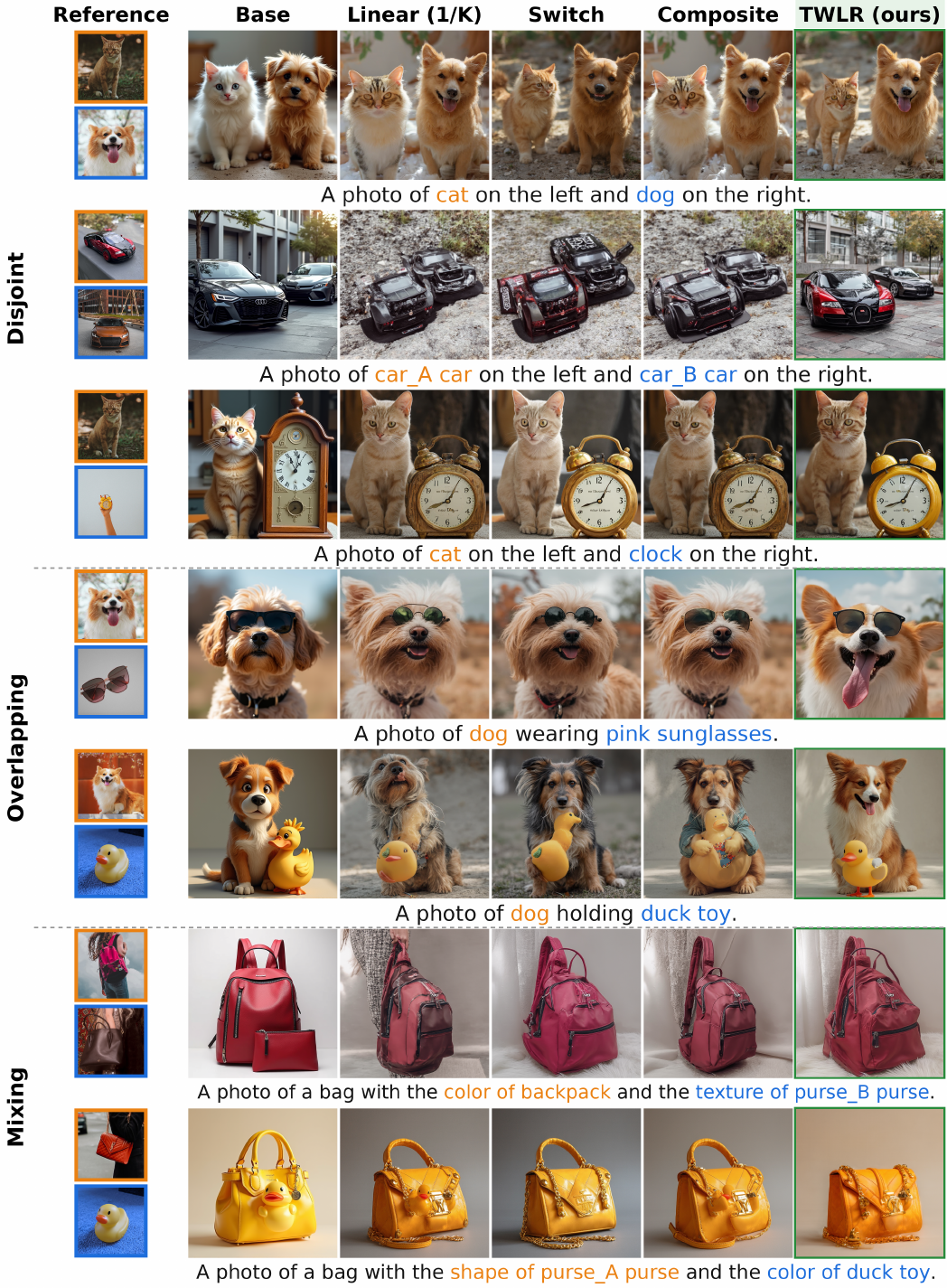}
  \caption{\textbf{Qualitative comparison, every method} (seven rows across the three scenarios; the \method{} column uses the preview masks). Figure~\ref{fig:qual} shows only the strongest baseline; this grid adds the reference photographs, the base model and LoRA Composite. Methods share the seed within a row and all adapters come from the same pool with no per-method tuning. Rows~3, 5 and~7 are Figure~\ref{fig:teaser}'s prompts (cat and clock: held-out confirmation cohort, seed 406; dog and duck toy: main benchmark; bag: one of Part~\ref{app:partD}'s high-contrast mixing requests, seed 306), each beside its same-seed baselines. Merging and both decoding-level baselines return a generic dog in rows~1, 4 and~5 and lose the red Bugatti in row~2, while \method{} keeps the referenced subject in each.}
  \label{fig:qual_full}
\end{figure*}

Four figures collect the visual evidence quoted throughout the paper.
Figure~\ref{fig:qual} shows each scenario against linear merging and the strongest baseline.
Figure~\ref{fig:main} plots the main quantitative results, and Figure~\ref{fig:story} the analysis panels: the Catch-22 sweep, the fate of our own rejected method candidates, and threshold robustness.
Figure~\ref{fig:qual_full} extends Figure~\ref{fig:qual}'s grid to every method at shared seeds.



\bibliography{main}

\end{document}